\documentclass[sigconf, authorversion=true, nonacm=true]{acmart}

\AtBeginDocument{%
  }

\usepackage{tikz}
\usetikzlibrary{
    positioning,
    arrows.meta,
    shapes.geometric,
    calc,
    fit
}

\usepackage[final]{fixme}
\fxsetup{
  layout=inline,
  theme=color
}
\FXRegisterAuthor{fm}{afm}{FM}   
\FXRegisterAuthor{ms}{ams}{MSk}   
\FXRegisterAuthor{mt}{amt}{MT}   

\usepackage{algorithm,algpseudocode}
\usepackage{graphicx}
\usepackage{subcaption}

\usepackage[nameinlink]{cleveref}

\newcommand{\squishlist}{
  \begin{list}{$\bullet$}{
    \setlength{\itemsep}{0pt}
    \setlength{\parsep}{3pt}
    \setlength{\topsep}{3pt}
    \setlength{\partopsep}{0pt}
    \setlength{\leftmargin}{1.5em}
    \setlength{\labelwidth}{1em}
    \setlength{\labelsep}{0.5em}
  }
}
\newcommand{\squishend}{\end{list}}

\begin{document}

\title{A Hybrid Approach for Mining Causal Dependencies\\ within the ATTICA Cohort Study}

\author{Faten Miqdat}
\affiliation{%
  \institution{University of Luxembourg}
  \city{}
  \country{}
}

\author{Maciej Skorski}
\affiliation{%
  \institution{University of Luxembourg}
  \city{}
  \country{}
}

\author{Martin Theobald}
\affiliation{%
  \institution{University of Luxembourg}
  \city{}
  \country{}
}

\begin{abstract}
Cardiovascular diseases (CVDs) remain among the leading causes of morbidity
and mortality worldwide, despite decades of research on clinical and
lifestyle-related risk factors \cite{roth2020global}. Traditional predictive
models, such as logistic regression and modern machine-learning approaches,
are effective in identifying individuals at high risk, but they primarily
answer the associational question, {\em ``Who is at risk?''}, rather than the
interventional question, {\em ``What should be changed to reduce risk?''}
\cite{bareinboim2025causalai,kleinberg2011biomedical}. 
Cardiovascular risk assessment commonly includes non-modifiable background
characteristics such as age, sex, and family history, which are useful for
risk stratification but are not themselves actionable intervention targets
\cite{pitsavos2003attica}. Investigating these aspects within large clinical cohorts for the semi-automated 
discovery of causal relationships thus calls for combining Causal Artificial 
Intelligence (Causal AI) with expert domain knowledge.

Recent advances in Causal AI, grounded in Structural Causal Models (SCMs) and Pearl's Causal Hierarchy, provide a formal framework for reasoning about interventions and counterfactuals from observational data. Within this framework, questions concerning the effects of modifying lifestyle exposures, such as diet, smoking, and physical activity, are formulated as interventional rather than purely observational questions. Modern open-source causal-inference tools operationalise different parts of this workflow. {\tt DoWhy} \cite{sharma2020dowhy,sharma2020dowhy_JMLR} supports causal-model specification, identification, estimation, and robustness analysis, while {\tt causal-learn} \cite{zheng2024causallearn} provides implementations of causal-discovery algorithms, including the Peter-Clark (PC) and Fast Causal Inference (FCI) algorithms.
This paper investigates the relationship between baseline
Medi\-terra\-nean-diet adherence and ten-year all-cause mortality within a
causal-inference framework based on the ATTICA study, a
popu\-lation-based cardiovascular cohort of 3,042 adults
\cite{pitsavos2003attica}. After follow-up validation, the longitudinal
dataset used in this work contained 2,110 participants. The heterogeneous ATTICA variables are cleaned, semantically engineered, and organised into nine clinically interpretable domains representing demographic, socioeconomic, behavioural, dietary, anthropometric, metabolic, biomarker, and clinical characteristics. A {\em Hybrid Causal AI} workflow combines sparse dependency estimation using (i) Graphical Lasso, (ii) expert knowledge that jointly encodes biomedical plausibility and causal ordering, and (iii) constraint-based causal discovery using PC and FCI. The expert knowledge is translated into directed graphical constraints for PC and FCI, while Graphical Lasso contributes undirected statistical support for candidate adjacencies.
\end{abstract}
\maketitle

\renewcommand{\shortauthors}{F.~Miqdat et al.}

\section{Introduction}

\smallskip
\noindent\textbf{Motivation \& Problem Setting.} Cardiovascular diseases (CVDs) remain among the leading causes of morbidity and mortality worldwide and continue to pose a major public-health challenge. Their development results from complex interactions among demographic, socioeconomic, behavioural, dietary, anthropometric, metabolic, inflammatory, and clinical factors that evolve over time. Consequently, cardiovascular prevention relies on understanding not only individual risk factors, but also the mechanisms through which they influence disease progression.

Most established cardiovascular risk models are predictive \cite{wang2026}. They estimate the probability that an individual will experience a cardiovascular event or even die within a specified period based on observed characteristics. Although such models provide valuable support for risk stratification and clinical prognosis, they primarily describe statistical associations and do not determine whether modifying a particular factor would change the outcome \cite{hasani2024causalpathways}. For example, variables such as age or family history are consistently associated with cardiovascular risk but cannot be altered through clinical intervention, whereas modifiable factors may influence disease through multiple interconnected pathways that are not fully captured by conventional predictive models.

This distinction has motivated increasing interest in \emph{causal inference}, a field concerned with estimating the consequences of interventions rather than merely identifying associations. Causal inference is commonly formulated through \emph{Structural Causal Models} (SCMs), which represent assumptions about causal relationships using structural equations and directed graphs. These graphical models explicitly encode concepts such as confounding, mediation, and causal pathways, providing a principled framework for distinguishing correlation from causation and for reasoning about interventions using observational data \cite{Pearl2009Causality}.

Recent developments in \emph{Causal Artificial Intelligence} (Causal AI) extend these principles by integrating causal reasoning with modern data-driven methods. Rather than replacing statistical or epidemiological analyses, Causal AI combines causal models, graphical learning algorithms, and effect-estimation techniques to investigate intervention-oriented questions from observational datasets. This capability is particularly valuable in cardiovascular research, where long-term randomised studies are often unavailable, impractical, or limited in their ability to capture complex real-world populations \cite{kleinberg2011biomedical,Pearl2009Causality}.

\smallskip
\noindent\textbf{ATTICA Cohort Study.} The ATTICA cohort provides an appropriate environment for studying these challenges. It contains a rich collection of demographic, socioeconomic, lifestyle, anthropometric, metabolic, biomarker, psychosocial, and clinical variables collected from an original cohort of 3,042 adults; after follow-up validation, the longitudinal extract used in this work contained 2,110 participants together with long-term follow-up information. While this diversity offers substantial opportunities for causal analysis, it also introduces methodological challenges. The large number of heterogeneous variables, combined with missing values, different measurement scales, and complex dependency structures, makes direct application of causal discovery algorithms to raw attributes computationally demanding and often results in dense and clinically difficult-to-interpret graphs. Conversely, constructing a complete causal graph manually depends heavily on expert knowledge and becomes increasingly difficult as the number of variables grows.

\smallskip
\noindent\textbf{Outline \& Contributions.} Motivated by these challenges, our work investigates how established causal theory can be combined with biomedical domain knowledge and data-driven structure learning to create a practical and reproducible framework for cardiovascular analysis. Rather than proposing a new causal discovery algorithm, the work develops a {\em Hybrid Causal AI} framework that organises heterogeneous biomedical variables into clinically meaningful domains and integrates sparse dependency estimation, expert-informed background knowledge, constraint-based causal discovery, and causal-effect estimation within a unified analytical workflow. This framework is subsequently evaluated using the ATTICA cohort with a focus on studying the relationship between Mediterranean-diet adherence and ten-year all-cause mortality.
Our main contributions with this work are summarised as follows:
\squishlist
\item[\textbf{(i)}] the design of a reproducible Hybrid Causal AI framework that integrates causal theory, biomedical knowledge, and data-driven structure learning for cardiovascular analysis;
\item[\textbf{(ii)}] the development of a clinically interpretable domain-level representation that transforms heterogeneous ATTICA variables into nine semantically meaningful cardiovascular domains;
\item[\textbf{(iii)}] a comparative evaluation of unconstrained, expert-constrained, and hybrid PC and FCI causal-discovery strategies; and
\item[\textbf{(iv)}] graph-informed estimation of the relationship between
Medi\-terranean-diet adherence and ten-year all-cause mortality, with various sensitivity analyses across a contrastive sub-cohort of 1,833 ATTICA participants.
\squishend
\section{Background \& Related Work}

The formal basis of this work follows the structural account developed in
Bareinboim's \emph{``Causal Artificial Intelligence: A Roadmap for Building
Causally Intelligent Systems''} \cite{bareinboim2025causalai}. The book provides the
main notation and terminology used throughout this work: Structural Causal Models, causal
diagrams, interventions, the Pearl Causal Hierarchy, and structural learning.
These concepts are adap\-ted here to the ATTICA cardiovascular cohort and later
connected to the practical implementations of the Peter-Clark (PC) and Fast Causal
Inference (FCI) algorithms used in our empirical analysis.

\subsection{Structural Causal Models}

Structural Causal Models (SCMs) provide the mathematical framework for
representing causal assumptions and reasoning about interventions. Following
Bareinboim \cite{bareinboim2025causalai}, an SCM is defined as the 4-tuple
\begin{equation}
\mathcal{M}=\langle\mathbf{U},\mathbf{V},\mathbf{F},P(\mathbf{U})\rangle,
\end{equation}
where $\mathbf{U}$ denotes the set of exogenous variables, $\mathbf{V}$ denotes
the set of endogenous variables, $\mathbf{F}$ is the collection of structural
functions, and $P(\mathbf{U})$ is a probability distribution over the
exogenous variables. Unlike purely probabilistic models, SCMs explicitly
represent the mechanisms through which variables influence one another,
providing a formal basis for causal reasoning, interventions, and
counterfactual analysis.

Each endogenous variable $V_i\in\mathbf{V}$ is determined by a structural
function of its direct causes and exogenous disturbances,
\begin{equation}
V_i=f_i(PA_i,U_i),
\end{equation}
where $PA_i$ denotes the set of endogenous parent variables of $V_i$,
$U_i$ represents exogenous factors that affect $V_i$, and $f_i(\cdot)$
describes the causal mechanism that generates its value.

For example, in the ATTICA cohort, the obesity domain can be conceptually
represented as
\begin{equation}
\mathit{Obesity}=f(Age,Sex,PhysAct,Diet,U_{\mathit{Obesity}}),
\end{equation}
where \textit{Age}, \textit{Sex}, \textit{PhysAct}, and
\textit{Diet} are observed variables, while
$U_{\mathit{Obesity}}$ represents unobserved influences such as genetic or
environmental factors that are not explicitly measured. Likewise, the
ten-year mortality outcome is assumed to depend on several upstream domains,
including behavioural, metabolic, biomarker, and clinical factors.

The structural functions induce a \emph{causal diagram}, which is a directed
acyclic graph (DAG) whose nodes represent variables and whose directed edges
represent direct causal relationships. A directed edge $X\rightarrow Y$
indicates that $X$ is a direct argument of the structural function generating
$Y$, i.e., $Y = f(X)$. Consequently, the graph represents assumptions about the underlying
causal data-generating process rather than merely displaying statistical
associations.

A key feature of SCMs is their ability to represent interventions through the
\emph{do-operator}. An intervention on a variable $X$ is denoted by
$do(X=x)$ and is implemented by replacing the original structural function
for $X$ with the constant assignment
\begin{equation}
X=x.
\end{equation}

This operation removes the influence of the original causes of $X$ and
produces a modified causal model. Consequently, the observational quantity
\begin{equation}
P(Y\mid X=x)
\end{equation}
and the interventional quantity
\begin{equation}
P(Y\mid do(X=x))
\end{equation}
have different interpretations. The first describes the probability of
observing $Y$ among individuals with $X=x$, whereas the second represents
the probability of $Y$ after actively intervening to set $X$ to the value
$x$.

In this work, and following \cite{georgoulis_mediterranean_2024}, $X$ may correspond to baseline Mediterranean-diet adherence \cite{panagiotakos2006meddietscore}
(quantified for short as \textit{``MedDietScore''}), while $Y$ may denote ten-year all-cause mortality.
Thus, $P(Y\mid X=x)$ describes the observed mortality risk among individuals
with a certain level of adherence to the diet, while
$P(Y\mid do(X=x))$ represents the mortality distribution that would be
expected if adherence to the Mediterranean-diet could be externally modified while
preserving the remaining causal mechanisms.

\subsection{Basic Graphical Concepts}

The interpretation of a variable depends on the causal question being asked.
For a specified exposure \(X\) and outcome \(Y\), a \emph{confounder} is a
common cause of both variables and can create a non-causal association between
them. A \emph{mediator} lies on a directed causal pathway from \(X\) to \(Y\)
and transmits part of the exposure effect. A \emph{collider} is a common effect
of two variables, as in \(X \rightarrow C \leftarrow Y\); conditioning on a
collider can open an otherwise blocked path and introduce bias. These roles are
query-specific: the same variable may play different roles under different
treatment--outcome questions.

These distinctions are essential in the ATTICA analysis. For example,
socioeconomic and behavioural factors may confound the relationship between
diet and cardiovascular outcomes, while obesity, metabolic dysfunction, and
biomarkers may represent intermediate mechanisms. Their treatment in the
analysis must therefore follow the assumed causal graph rather than a purely
correlational variable-selection procedure.

\subsection{The Pearl Causal Hierarchy}

The Pearl Causal Hierarchy (PCH) provides a unified framework for classifying
causal questions according to the type of reasoning they require. As presented
by Bareinboim \cite{bareinboim2025causalai}, the hierarchy consists of three
progressively more expressive layers, where each higher layer requires stronger
causal assumptions than the one below it.
\squishlist
\item \textbf{Layer 1 -- Associational (``Seeing''):} concerns questions that
can be answered directly from observed data through statistical
associations, such as $P(Y \mid X)$.
These questions describe what is observed but do not explain why the
relationship exists.
\item \textbf{Layer 2 -- Interventional (``Doing''):} concerns the effects of
actions or interventions and is represented by expressions, such as $P(Y \mid do(X))$.
Answering these questions requires explicit causal assumptions encoded by
an SCM and its associated causal graph.
\item \textbf{Layer 3 -- Counterfactual (``Imagining''):} concerns hypothetical
reasoning about alternative realities. Counterfactual quantities, such as
$Y_x$, answer questions of the form: {\em ``What would the outcome have been had
a different action been taken, given what was actually observed?''}
\squishend

A fundamental result is the \emph{Causal Hierarchy Theorem}, which states that
information available at a lower layer is generally insufficient to answer
questions at a higher layer without additional causal assumptions
\cite{bareinboim2025causalai}. Consequently, statistical associations alone cannot
identify the effect of an intervention, and interventional models cannot, in
general, answer counterfactual questions without additional structural
information.
This distinction is particularly relevant in cardiovascular epidemiology.
Observational analyses of the ATTICA cohort can reveal that Mediterranean-diet
adherence, smoking behaviour, obesity, or metabolic abnormalities are
associated with cardiovascular outcomes. Such analyses correspond to
\textbf{Layer~1} because they describe relationships observed in the data.
However, answering questions such as
\begin{quote}
\emph{``Would improving Mediterranean-diet adherence reduce the probability of
ten-year mortality?''}
\end{quote}
requires moving to \textbf{Layer~2}, where interventions are represented using
the \emph{do}-operator and supported by an SCM together with explicit causal
assumptions.

The methodology developed in this work is primarily situated at the
interventional level of the Pearl Causal Hierarchy. The proposed {\em Hybrid Causal
AI} framework first combines biomedical domain knowledge, semantic variable
organisation, sparse dependency estimation, and causal discovery to construct a
causal graph that represents the underlying assumptions about the ATTICA data.
This graph is subsequently used to identify and estimate selected
intervention-oriented causal effects. Although counterfactual reasoning
constitutes the highest level of the hierarchy, individual-level
counterfactual analysis lies beyond the scope of the present work and is left
for future research.

\subsection{Structural Learning from Observational Data}

The previous section showed that answering interventional questions at
Layer~2 of the Pearl Causal Hierarchy requires a Structural Causal Model
(SCM). In practice, however, the underlying causal graph is rarely known in
advance. Especially in observational biomedical studies, such as the ATTICA
cohort, prior knowledge is often incomplete and many causal relationships
cannot be specified with certainty. Consequently, an important challenge is
to learn plausible causal structures directly from observational data while
respecting the assumptions of causal inference.

This task is known as \emph{structural learning} (or \emph{causal discovery})
and forms one of the central topics in Bareinboim's treatment of Causal AI
\cite{bareinboim2025causalai}. Rather than estimating causal effects directly,
structural learning aims to recover the graphical structure of an SCM by
combining observed statistical dependencies with causal assumptions.
For example, suppose that the ATTICA dataset contains the variables
Smoking, Obesity, and Mortality. If the
observed data indicate that Smoking and Mortality remain statistically
dependent even after conditioning on other relevant variables, structural
learning may retain an edge between these variables. Conversely, if Smoking
and Mortality become conditionally independent after adjusting for an
appropriate set of variables, the corresponding edge may be removed from the
graph. In this way, conditional independence relationships provide evidence
about the possible underlying causal structure.

Constraint-based algorithms, such as the Peter--Clark (PC) and
Fast Causal Inference (FCI) algorithms, operationalise this principle by repeatedly
performing conditional independence tests to estimate the graph skeleton and
subsequently orient edges whenever the observed independencies and causal
assumptions permit it \cite{spirtes2000cps}. Figure~1.1
illustrates this general process.
Although both algorithms belong to the same constraint-based family, they
address different causal assumptions. PC assumes \emph{causal sufficiency},
meaning that all common causes of the observed variables are measured.
Consequently, it produces what is called a {\em Completed Partially Directed Acyclic Graph}
(CPDAG), representing the Markov equivalence class of compatible causal
graphs. In contrast, FCI relaxes the causal sufficiency assumption by
allowing latent confounders and selection bias, expressing the remaining
uncertainty through a {\em Partial Ancestral Graph} (PAG).

\begin{figure}[htbp]
\centering

\begin{tikzpicture}[
    scale=0.72, transform shape,
    >=Latex,
    font=\small,
    common/.style={
        draw,
        rounded corners=2mm,
        align=center,
        text width=5.8cm,
        minimum height=9mm,
        inner sep=4pt
    },
    branch/.style={
        draw,
        rounded corners=2mm,
        align=center,
        text width=4.1cm,
        minimum height=13mm,
        inner sep=4pt
    },
    output/.style={
        draw,
        rounded corners=2mm,
        align=center,
        text width=3.4cm,
        minimum height=10mm,
        inner sep=4pt
    },
    arrow/.style={
        ->,
        line width=0.7pt
    }
]


\node[common] (data) {
    \textbf{Observational Data}\\
    ATTICA domain-level representation
};

\node[common, below=5mm of data] (ci) {
    \textbf{Conditional-Independence Testing}\\
    Test marginal and conditional associations
};

\node[common, below=5mm of ci] (skeleton) {
    \textbf{Skeleton Learning}\\
    Remove conditionally independent adjacencies
};

\node[common, below=5mm of skeleton] (sepsets) {
    \textbf{Separating Sets}\\
    Record conditioning sets associated with removed edges
};

\node[common, below=5mm of sepsets] (colliders) {
    \textbf{Collider Identification}\\
    Orient supported unshielded triples
};


\node[
    branch,
    below=10mm of colliders,
    xshift=-3.6cm
] (pc) {
    \textbf{PC Orientation}\\
    Apply orientation rules under
    causal-sufficiency assumptions
};

\node[
    branch,
    below=10mm of colliders,
    xshift=3.6cm
] (fci) {
    \textbf{FCI Refinement and Orientation}\\
    Account for possible latent confounding
    and apply PAG orientation rules
};


\node[output, below=5mm of pc] (cpdag) {
    \textbf{CPDAG}\\
    PC equivalence-class representation
};

\node[output, below=5mm of fci] (pag) {
    \textbf{PAG}\\
    FCI equivalence-class representation
};


\draw[arrow] (data) -- (ci);
\draw[arrow] (ci) -- (skeleton);
\draw[arrow] (skeleton) -- (sepsets);
\draw[arrow] (sepsets) -- (colliders);

\draw[arrow] (colliders.south) -- ++(0,-3mm)
    -| (pc.north);

\draw[arrow] (colliders.south) -- ++(0,-3mm)
    -| (fci.north);

\draw[arrow] (pc) -- (cpdag);
\draw[arrow] (fci) -- (pag);

\end{tikzpicture}

\vspace{4mm}

\captionsetup{justification=centering}
\caption{General workflow of constraint-based causal discovery using PC and FCI.}
\label{fig:constraint_learning}

\end{figure}
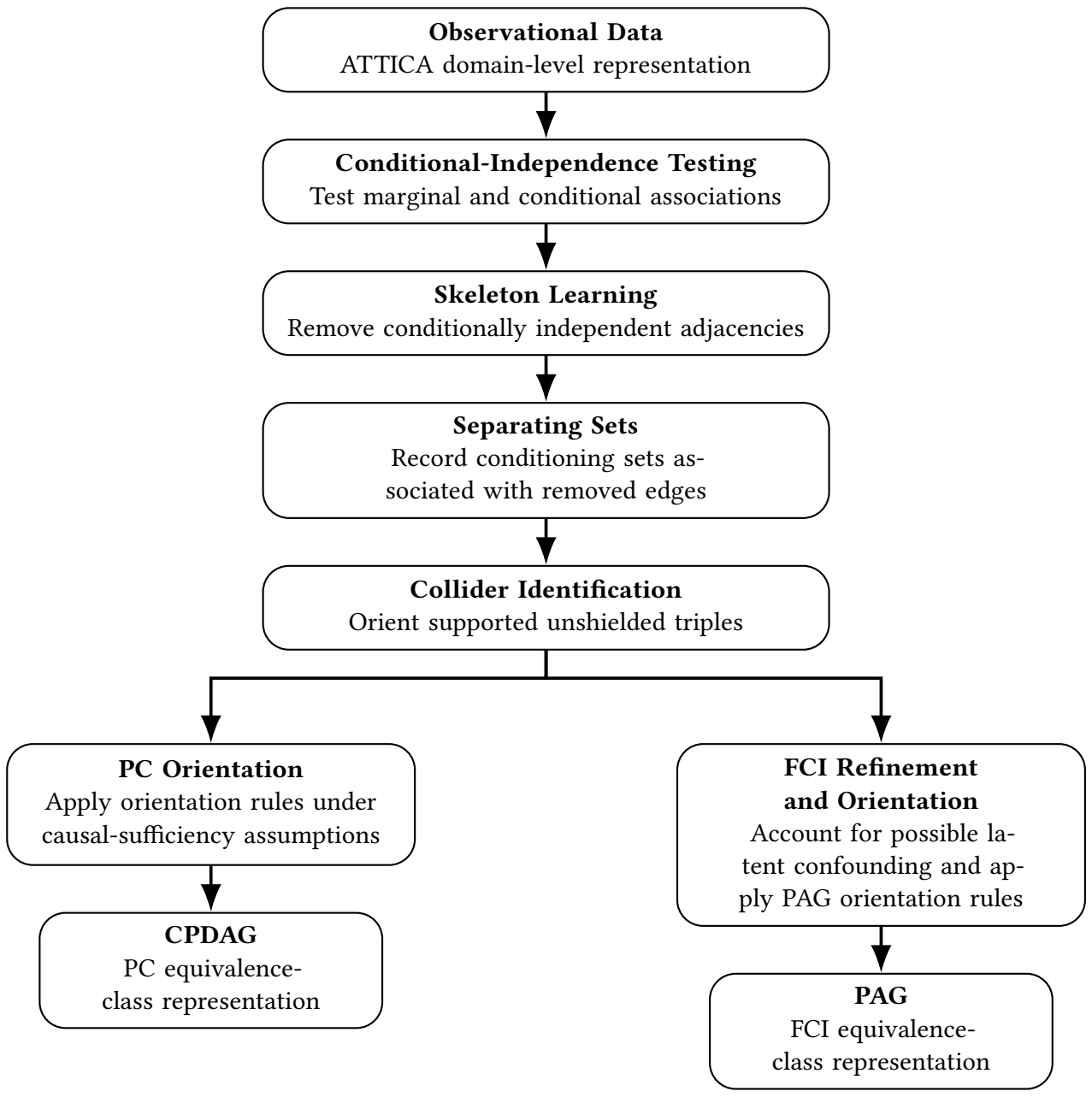

Within our work, structural learning is applied after organising the raw
ATTICA variables into {\em nine clinically meaningful domains}. Rather than performing
causal discovery directly on hundreds of heterogeneous attributes, the
proposed Hybrid Causal AI framework first constructs an interpretable
domain-level representation, then applies PC and FCI to investigate the
causal relationships among these domains. This strategy improves both the
interpretability and the stability of the learned structures while remaining
consistent with the theoretical principles introduced by the Pearl Causal
Hierarchy.
Open-source libraries, such as {\tt DoWhy}\footnote{\url{https://github.com/py-why/dowhy}} 
and {\tt causal-learn}\footnote{\url{https://github.com/py-why/causal-learn}}, 
provide an operational separation among
causal-model specification, graphical identification, effect estimation, and
refutation \cite{sharma2020dowhy,zheng2024causallearn}. This separation is conceptually relevant to
our work on ATTICA because learning a graph, identifying an estimand from that graph,
and numerically estimating the estimand are distinct analytical tasks.
\section{Hybrid Causal AI Framework}
\label{sec:framework}

The preceding theoretical foundations show that intervention-orien\-ted
reasoning requires both an explicit causal model and assumptions about the
underlying causal structure. In observational biomedical studies, however, the
complete structure is rarely known, while relying exclusively on automated
discovery may produce unstable or clinically implausible results. The approach
proposed here therefore combines causal theory, statistical evidence,
and biomedical knowledge within one auditable workflow.
The term \emph{hybrid} here refers to the integration of four complementary
components. First, heterogeneous ATTICA attributes are transformed into a
domain-level representation that reflects major cardiovascular mechanisms.
Second, cross-validated Graphical Lasso \cite{friedman2008glasso} provides an undirected sparse
conditional-dependency support layer. Third, constraint-based discovery using
PC and FCI is combined with an expert cardiovascular DAG that encodes both
biomedical plausibility and causal ordering. Fourth, the resulting causal
structures support graphical identification and selected effect-estimation
analyses. Consequently, our Hybrid Causal AI framework can be outlined 
into the following four components.

\smallskip
\noindent\textbf{Representation.} 
The first component addresses the representation problem. Direct causal
discovery over the raw ATTICA variables would involve many overlapping
measurements, derived indicators, repeated clinical attributes, and variables
expressed on different scales. The proposed approach therefore organises the
eligible baseline variables into nine domains:
\emph{Demographics}, \emph{Socioeconomic Status}, \emph{Behavioral},
\emph{Diet}, \emph{Obesity}, \emph{Metabolic}, \emph{Biomarkers},
\emph{Conditions}, and \emph{Outcome}. The \emph{Diet} domain represents
baseline Mediterranean-diet adherence derived from \textit{MedDietScore},
whereas the \emph{Outcome} domain represents ten-year all-cause mortality.

\smallskip
\noindent\textbf{Graphical Lasso.} 
The second component uses Graphical Lasso to estimate a regularised undirected
conditional-dependency structure among the domains. The regularisation
parameter is selected through five-fold cross-validation, and non-zero
off-diagonal precision entries define the sparse support. Partial correlations
are retained for interpretation of sign and magnitude. This layer is
statistical rather than causal and does not determine edge direction.

\smallskip
\noindent\textbf{Constrained Causal Discovery.} 
The third component applies PC and FCI under three configurations.
Unconstrained discovery provides a data-driven baseline. An
expert-constrained configuration supplies directional background knowledge
derived from the expert cardiovascular DAG,  while PC and FCI retain a complete 
initial adjacency space and determine the skeleton from the data. The hybrid 
configuration combines the same expert-derived
directional constraints with a candidate adjacency set formed from the union of
Graphical-Lasso-supported pairs and the skeleton of the expert DAG.
The expert DAG is not treated as validated ground truth and its adjacencies are
not forced to remain in the learned graph. For an expert relationship
$X\rightarrow Y$, the reverse direction $Y\rightarrow X$ is prohibited, while
PC or FCI may still remove the adjacency when conditional-independence evidence
supports its removal. The framework therefore keeps data- and
expert-derived information conceptually distinct while allowing them to operate
within the same discovery procedure.

\smallskip
\noindent\textbf{Sensitivity Analyses.} 
The fourth component finally uses the selected causal representation to investigate the relationship between baseline Mediterranean-diet adherence and ten-year all-cause mortality. The graph determines which variables may require
adjustment and which variables should be interpreted as downstream mechanisms.
The balanced reference analysis is complemented by various sensitivity analyses 
across a contrastive sub-cohort of 1,833 ATTICA participants. A
separate within-biomarker experiment examines structural discovery at a finer
level of biomedical representation.

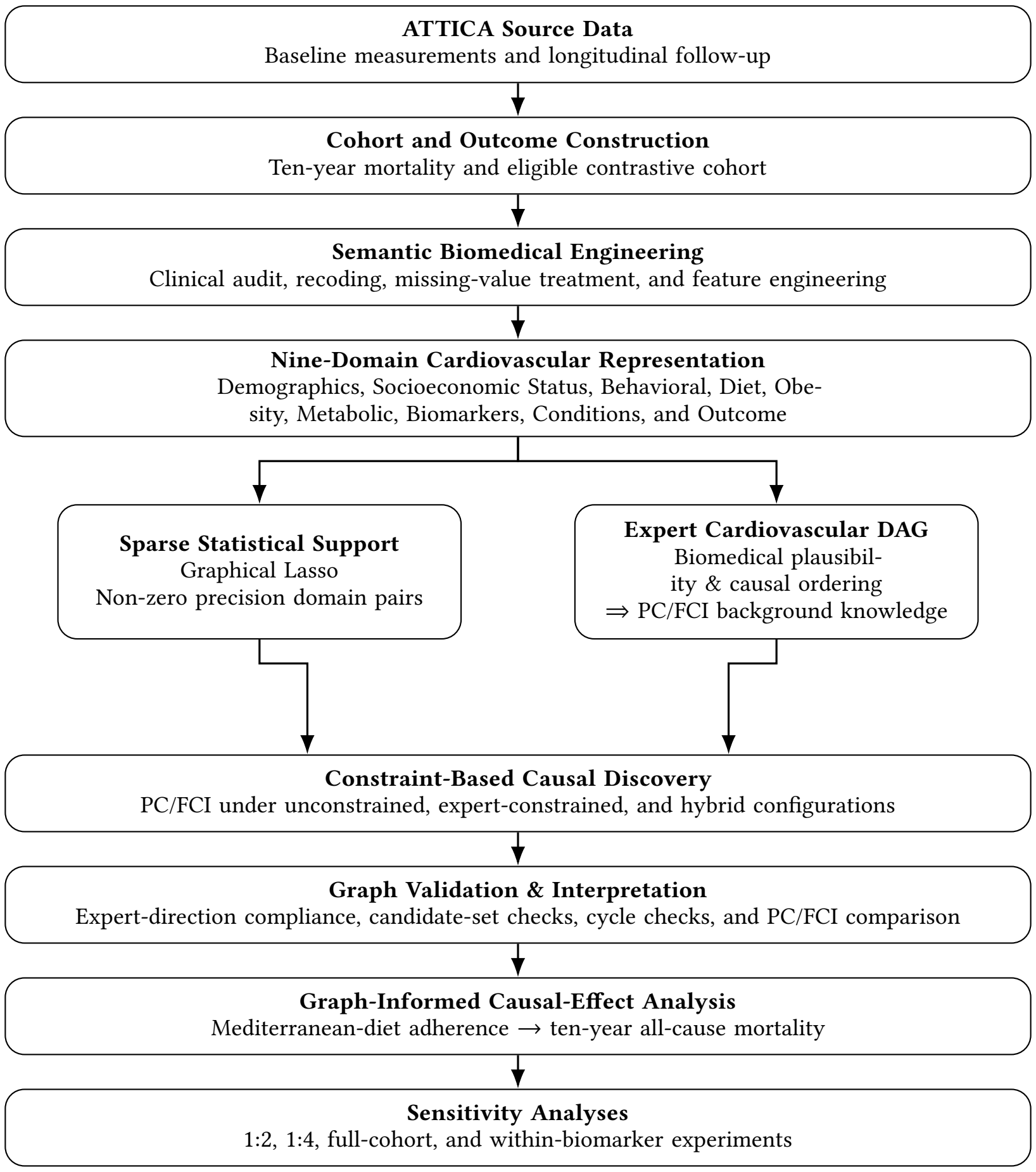
\begin{figure*}[htb]
\centering
\begin{tikzpicture}[
    node distance=3.5mm,
    >=Latex,
    font=\footnotesize,
    main/.style={
        draw,
        rounded corners=2mm,
        align=center,
        text width=10.5cm,
        minimum height=8mm,
        inner sep=3pt
    },
    evidence/.style={
        draw,
        rounded corners=2mm,
        align=center,
        text width=4.0cm,
        minimum height=14mm,
        inner sep=3pt
    },
    arrow/.style={->,line width=0.6pt}
]

\node[main] (source) {
    \textbf{ATTICA Source Data}\\
    Baseline measurements and longitudinal follow-up
};
\node[main, below=of source] (cohort) {
    \textbf{Cohort and Outcome Construction}\\
    Ten-year mortality and eligible contrastive cohort
};
\node[main, below=of cohort] (semantic) {
    \textbf{Semantic Biomedical Engineering}\\
    Clinical audit, recoding, missing-value treatment, and feature engineering
};
\node[main, below=of semantic] (domains) {
    \textbf{Nine-Domain Cardiovascular Representation}\\
    Demographics, Socioeconomic Status, Behavioral, Diet, Obesity, Metabolic,
    Biomarkers, Conditions, and Outcome
};

\node[evidence, below=7mm of domains, xshift=-2.7cm] (sparse) {
    \textbf{Sparse Statistical Support}\\
    Graphical Lasso\\
    Non-zero precision domain pairs
};
\node[evidence, below=7mm of domains, xshift=2.7cm] (expert) {
    \textbf{Expert Cardiovascular DAG}\\
    Biomedical plausibility \& causal ordering\\
    $\Rightarrow$ PC/FCI background knowledge
};

\node[main, below=12mm of sparse, xshift=2.7cm] (discovery) {
    \textbf{Constraint-Based Causal Discovery}\\
    PC/FCI under unconstrained, expert-constrained, and hybrid configurations
};
\node[main, below=of discovery] (validation) {
    \textbf{Graph Validation \& Interpretation}\\
    Expert-direction compliance, candidate-set checks, cycle checks, and PC/FCI comparison
};
\node[main, below=of validation] (effect) {
    \textbf{Graph-Informed Causal-Effect Analysis}\\
    Mediterranean-diet adherence $\rightarrow$ ten-year all-cause mortality
};
\node[main, below=of effect] (sensitivity) {
    \textbf{Sensitivity Analyses}\\
    $1{:}2$, $1{:}4$, full-cohort, and within-biomarker experiments
};

\draw[arrow] (source) -- (cohort);
\draw[arrow] (cohort) -- (semantic);
\draw[arrow] (semantic) -- (domains);
\draw[arrow] (domains.south) -- ++(0,-2.5mm) -| (sparse.north);
\draw[arrow] (domains.south) -- ++(0,-2.5mm) -| (expert.north);
\draw[arrow] (sparse.south) -- ++(0,-2.5mm) -| ([xshift=-2.2cm]discovery.north);
\draw[arrow] (expert.south) -- ++(0,-2.5mm) -| ([xshift=2.2cm]discovery.north);
\draw[arrow] (discovery) -- (validation);
\draw[arrow] (validation) -- (effect);
\draw[arrow] (effect) -- (sensitivity);
\end{tikzpicture}

\caption{Overview of the Hybrid Causal AI framework for the ATTICA cohort. The expert cardiovascular DAG is the single prior directional model; no separate temporal ordering layer is used.}
\label{fig:hybrid_causal_ai_framework}
\end{figure*}

\smallskip
The complete analytical architecture is summarised in
Figure~\ref{fig:hybrid_causal_ai_framework}. The framework separates
biomedical representation, structural learning, and causal-effect analysis so
that the assumptions introduced at each stage remain explicit and auditable.
The proposed approach is hybrid because it combines causal theory
with executable data analysis, sparse statistical evidence with an explicit
expert causal model, and structural learning with intervention-oriented effect
estimation. Its purpose is not to present one learned graph as unquestionable
causal truth, but to make the source and role of each structural assumption
explicit and auditable.

\section{Outcome Definition, Cohort \& Attribute Selection}
\label{sec:attica_dataset}

The complete ATTICA cohort study captures $N=3,042$ adults with a follow-up time of up to twenty years \cite{pitsavos2003attica}. By excluding participants with missing mortality status or follow-up duration, this cohort is first reduced to a working set of $N_{\mathrm{validated}}=2{,}110$ participants. Moreover, to reduce the impact of age as a principal demographic risk factor of CVD, we focus on {\em ten-year all-cause mortality} as outcome, and we further contrast participants who are confirmed to have died within this ten-year period from those that may have died just shortly thereafter or have incomplete follow-up data.

Formally, let \(D_i\) denote the all-cause mortality indicator for participant \(i\), and let \(F_i\) denote the corresponding follow-up duration in years. Then, we define the binary outcome variable $\mathit{mortality}_i$ for participant $i$ as
\begin{equation}
\mathit{mortality}_i
=
\begin{cases}
1 & \text{ if } D_i=1 \ \land\ F_i\leq10,\\
0 & \text{ if } D_i=0 \ \land\ F_i>10.
\end{cases}
\label{eq:ten_year_mortality}
\end{equation}
Participants assigned \(\mathit{mortality}_i=1\) are mortality cases because
they died within the first ten years of follow-up. Participants assigned
\(\mathit{mortality}_i=0\) are survivors because they remained alive beyond
ten years. Participants who died after ten years and participants who were observed alive
for ten years or less are not assigned a value by
Equation~\ref{eq:ten_year_mortality}. 
The resulting {\em contrastive cohort} contains
$N_{\mathrm{contrastive}}=1{,}833$, including 97 participants who died within ten years and 1,736 participants who
are confirmed to have survived beyond ten years.

Of the 210 source attributes described in the ATTICA codebook \cite{atticaCodebook}, we consider only those variables which have at least 50\% of their values present within the contrastive cohort. Specifically, for a predictor \(X_j\), {\em completeness} $C_j$ is defined as
\begin{equation}
C_j
=
\frac{
\sum_{i=1}^{N_{\mathrm{contrastive}}}
\mathbb{I}\left(X_{ij}\text{ is observed}\right)
}{
N_{\mathrm{contrastive}}
}
\times100,
\end{equation}
where \(\mathbb{I}(\cdot)\) is the indicator function for a value being present. A predictor is therefore retained when $C_j\geq50\%$.
124 variables satisfy this completeness condition, while 86 are removed from the retained predictor set. Table \ref{tab:primary_cohort_construction} summarises these processing and cohort-construction steps.

\begin{table}[ht]
\centering
\caption{Construction of the contrastive cohort.}
\label{tab:primary_cohort_construction}
\begin{tabular}{lr}
\toprule
\textbf{Processing stage} & \textbf{Result} \\
\midrule
Complete ATTICA cohort & \(3{,}042\) \\
Validated ATTICA cohort & \(2{,}110\) \\
Ten-year contrastive cohort & 1,833 \\
Survivors beyond ten years & 1,736 \\
Mortality cases within ten years & 97 \\
\hline
Predictors retained at 50\% completeness & 124 \\
Predictors removed & 86 \\
Ten-year mortality outcome & 1 \\
\bottomrule
\end{tabular}
\end{table}

\section{Domain-Level Representation of ATTICA Attributes}
\label{sec:rw_attica}

ATTICA is a population-based cardiovascular cohort containing rich
baseline and longitudinal information on demographic, socioeconomic,
behavioural, dietary, anthropometric, metabolic, biochemical, clinical, and
follow-up characteristics. This breadth creates an opportunity
to investigate cardiovascular health as an interconnected system rather than
as a collection of isolated predictors.
At the same time, the dataset creates an important representation problem.
Many attributes are repeated measurements, alternative indicators of closely
related constructs, questionnaire-derived variables, biochemical measurements
from the same physiological process, or derived ratios and scores. Applying
causal discovery directly to all such variables can therefore produce a graph
whose complexity reflects measurement redundancy as much as the underlying
cardiovascular structure.

Previous ATTICA studies generally investigate selected exposures or predefined
groups of risk factors, including lifestyle behaviour,
Mediterranean-diet adherence, sleep, and long-term cardiovascular outcomes
\cite{damigou2023lifestyle,damigou2024sleep,georgoulis2024meddiet}. These
studies provide valuable epidemiological evidence, but their analytical
objectives differ from learning a system-level causal structure across a broad
set of heterogeneous measurements.
Our proposed representation, on the other hand, organises the 125 pre-selected ATTICA variables (including $\mathit{mortality}_i$)
into nine clinically interpretable analytical domains
\begin{equation}
\nonumber
\mathcal{V}
=
\left\{
\begin{aligned}
&\text{Demographics},\ \text{Socioeconomic Status},\ \text{Behavioral},\
\text{Diet},\\ &\text{Obesity},\
\text{Metabolic},\ \text{Biomarkers},\
\text{Conditions},\ \text{Outcome}
\end{aligned}
\right\}
\end{equation}
which form the fixed set of {\em vertices} $\mathcal{V}$ of the causal DAGs we aim to identify in the following steps.
These domains distinguish background susceptibility, socioeconomic context,
modifiable behavioural and dietary exposures, adiposity, metabolic
dysregulation, laboratory burden, established clinical conditions, and
mortality. Note that the Diet domain here is used specifically for baseline
Mediterranean-diet adherence. Likewise, Outcome represents 
ten-year all-cause mortality rather than
cardiovascular-specific death.

This abstraction provides two key advantages for causal discovery. First, it
reduces measurement redundancy and limits the dimensionality of
conditional-independence testing. Second, it produces graph nodes whose
interpretation is closer to the level at which cardiovascular domain knowledge
is commonly expressed. The same abstraction also introduces a limitation. Aggregation may preserve,
weaken, merge, or conceal dependencies that exist among individual
measurements. Consequently, the level of representation is itself an
analytical assumption. We refer the reader to the Appendix for a detailed description of the domain construction.

\subsection{Domain-Based Attribute Aggregation}
\label{sec:domain_score_construction}

The 124 retained source attributes are aggregated into eight predictor-domain scores:
Demographics, Socioeconomic Status, Behavioral, Diet, Obesity, Metabolic,
Biomarkers, and Conditions. For these, we perform further processing steps, including (i) median imputation of missing values, (ii) direction alignment and (iii) standard-scaling, before we (iv) aggregate and (v) normalize the attributes into our final weight matrix, which serves as input for the following causal-discovery steps. The only remaining attribute is the binary
$\mathit{mortality}_i$ variable, which forms the single attribute for the Outcome domain without
aggregation.

\smallskip
\noindent\textbf{Imputation.}
Let \(X_{ijk}\) denote the value of participant \(i\) for attribute \(j\) belonging to domain \(k\). Then, missing continuous values are replaced by the median of the
observed values for that attribute:
\begin{equation}
\widetilde{X}_{ijk}
=
\begin{cases}
X_{ijk}
& \text{if } X_{ijk} \text{ is observed},\\[0.3em]
\operatorname{median}
\left\{
X_{\ell jk}:X_{\ell jk}\text{ is observed}
\right\}
& \text{if } X_{ijk} \text{ is missing}.
\end{cases}
\label{eq:continuous_median_imputation}
\end{equation}

Categorical and binary variables are first recoded into numerical representations and then are imputed according to their domain. Mode imputation is used for selected binary indicators, whereas ordered numerical representations and continuous attributes are generally median-imputed with context-specific zero handling.
\begin{description}
    \item[\textbf{Mode imputation.}]
    Mode imputation is used for selected binary indicators after semantic
    recoding. The missing value is replaced by the most frequently observed
    valid category. This applies, for example, to selected demographic,
    behavioural, obesity, and metabolic-syndrome indicators.
    
    \item[\textbf{Context-specific zero handling.}]
    Zero is used when the domain construction gives it an explicit
    interpretation or when the corresponding domain configuration declares a
    zero-imputation convention. A clinically important example occurs in the
    Behavioral domain: confirmed never-smokers are assigned zero cumulative
    smoking exposure because the absence of exposure is known rather than
    missing.
 \end{description}

\smallskip
\noindent\textbf{Alignment.}
After imputation, each attribute is aligned according to its clinical
interpretation:
\begin{equation}
X^{*}_{ijk}
=
r_{jk}\widetilde{X}_{ijk}
\qquad
\text{ with } r_{jk}\in\{-1,1\},
\label{eq:direction_alignment}
\end{equation}
where \(r_{jk}=1\) preserves the original direction and \(r_{jk}=-1\)
reverses it.
For the risk-oriented domains, the direction is selected so that larger
values indicate greater susceptibility, disadvantage, exposure, or
physiological burden. Protective attributes, such as high-density lipoprotein
cholesterol, apolipoprotein A1, and creatinine clearance, are therefore
reversed before aggregation. Socioeconomic attributes are similarly aligned
so that a higher scores represent greater socioeconomic disadvantages.
Diet is the principal exception to the general risk orientation. Its
direction is preserved so that higher values indicate stronger
Mediterranean-diet adherence rather than greater risk.

\smallskip
\noindent\textbf{Standardisation.}
The aligned attributes still may be of different units and numerical ranges. For
example, age is measured in years, glucose in concentration units, while clinical
conditions often are binary indicators. Each attribute is therefore converted to a
standardised value:
\begin{equation}
Z_{ijk}
=
\frac{
X^{*}_{ijk}-\mu_{jk}
}{
\sigma_{jk}
},
\label{eq:component_standardisation}
\end{equation}
where \(\mu_{jk}\) and \(\sigma_{jk}\) are the sample mean and
sample standard deviation of aligned attribute \(j\) in domain \(k\), respectively.

This transformation expresses each observation relative to the attribute mean
in units of standard deviation. A positive standardised value therefore
indicates that the participant is above the analytical-cohort average in the
aligned direction.

\smallskip
\noindent\textbf{Aggregation.}
For a domain containing \(m_k\) attributes, the aggregated score is calculated
as their equal-weight mean:
\begin{equation}
A_{ik}
=
\frac{1}{m_k}
\sum_{j=1}^{m_k}
Z_{ijk}.
\label{eq:equal_weight_domain_score}
\end{equation}
Equal weighting prevents attributes with larger original numerical scales from
dominating the domain score and avoids introducing clinical weights that are
not supported by the study design. It does not imply that all measurements
have equal clinical importance.

\smallskip
\noindent\textbf{Normalization.}
To place the aggregated scores of the eight predictor domains into a common numerical range, each
score is finally transformed using min--max normalisation:
\begin{equation}
N_{ik}
=
\frac{
A_{ik}-\min_{\ell}(A_{\ell k})
}{
\max_{\ell}(A_{\ell l})-\min_{\ell}(A_{\ell k})
}.
\label{eq:minmax_domain_normalisation}
\end{equation}
Min--max normalisation subtracts the smallest observed domain value and divides
by the observed score range. Consequently,
\begin{equation}
N_{ik}\in[0,1]
\end{equation}
for all of the nine domains.
For Demographics (D), Socioeconomic Status (S), Behavioral (B), Obesity (O), Metabolic (M),
Biomarkers (K), and Conditions (C), larger values indicate greater relative burden.
For Diet (T), larger values indicate stronger Mediterranean-diet adherence.
The Outcome (Y) domain is not imputed, standardised, averaged, or min--max
normalised. It consists directly of the binary ten-year mortality variable
\begin{equation}
Y_i
=
\mathrm{mortality}_i
\in\{0,1\},
\end{equation}
where \(Y_i=1\) denotes death within ten years and \(Y_i=0\) denotes confirmed
survival beyond ten years as before.

\subsection{Weight Matrix}
\label{subsec:outcomes_domain_score}

The eight normalised predictor-domain scores plus the binary Outcome domain are
assembled into a {\em weight matrix} $\mathbf{X}$ in the following predefined order
\begin{equation}
\mathbf{X}
=
\left[
G\;
S\;
B\;
T\;
O\;
M\;
K\;
C\;
Y
\right]
\in\mathbb{R}^{1,833\times9},
\label{eq:final_balanced_domain_matrix}
\end{equation}
where the rows represent participants and the columns represent the nine
aggregated domains.

\section{Sparse Conditional-Dependency Estimation with Graphical Lasso}
\label{sec:sparse_dependency_estimation}

Next, we estimate a sparse conditional-dependency network from the nine-domain
matrix by using Graphical Lasso \cite{friedman2008glasso}. The purpose of this stage is
to identify domain pairs that remain associated after accounting for the other
observed domains and to reduce the number of candidate relationships considered
during hybrid causal discovery.
Graphical Lasso produces an undirected statistical network. Its output is
therefore interpreted as a data-supported candidate skeleton rather than as a
causal graph. The method identifies eligible adjacencies but does not determine
causal direction. For this purpose, the columns of $\mathbf{X}$ are once more 
standardised, since the Graphical Lasso penalty depends
on numerical scale; without standardisation, domains with larger variances
could affect the estimated structure more strongly.

\subsection{Cross-Validated Graphical Lasso \& Precision-Matrix Estimation}
\label{subsec:glasso_estimation}

Let \(\mathbf{S}\) denote the sample (i.e., observed) covariance matrix of the standardised
domains in our weight matrix $\mathbf{X}$, which we assume to be i.i.d. samples of a multivariate Gaussian distribution $X \sim \mathcal{N}(\mu, \Sigma)$. 
The covariance matrix $\Sigma$ thus summarises how pairs of domains vary together.
Graphical Lasso then estimates its inverse, called the {\em precision matrix} $\mathbf{\Theta} = \mathbf{\Sigma}^{-1}$.
Under a multivariate Gaussian model, a zero off-diagonal entry
\(\Theta_{ij}\) indicates that domains \(i\) and \(j\) are conditionally
independent given the remaining domains.
The regularised estimator then is
\begin{equation}
\widehat{\mathbf{\Theta}}_{\lambda}
=
\underset{\mathbf{\Theta}\succ0}{\operatorname{arg\,max}}
\left[
\log\det(\mathbf{\Theta})
-
\operatorname{tr}
\left(
\mathbf{S}\mathbf{\Theta}
\right)
-
\lambda
\left\|
\mathbf{\Theta}
\right\|_{1,\mathrm{off}}
\right],
\label{eq:graphical_lasso_objective}
\end{equation}
where:
\begin{itemize}
    \item \(\mathbf{S}\) is the empirical covariance matrix;
    \item \(\det(\mathbf{\Theta})\) is the determinant of the precision
    matrix;
    \item \(\operatorname{tr}(\mathbf{S}\mathbf{\Theta})\) is the trace
    term linking the estimated model to the observed covariance structure;
    \item \(\|\mathbf{\Theta}\|_{1,\mathrm{off}}\) is the sum of the
    absolute (L$_1$ normalised) off-diagonal precision entries; and
    \item \(\lambda\geq0\) is the regularisation parameter controlling the
    amount of sparsity.
\end{itemize}

The notation \(\mathbf{\Theta}\succ0\) requires the estimated precision
matrix to be positive definite. Increasing \(\lambda\) applies stronger
shrinkage, causing more off-diagonal entries to become zero and producing a
sparser network.
We select the regularisation parameter through five-fold cross-validation.
The participants $i$ are divided into five subsets. The model is repeatedly fitted
on four subsets and evaluated on the remaining subset, with each subset used
once for validation. The value of \(\lambda\) providing the best average
held-out fit is then selected. Cross-validation therefore determines the amount of
regularisation from the observed data rather than fixing it manually.

\subsection{Partial Correlations Derived from the Precision Matrix}
\label{subsec:partial_correlations}

The estimated precision entries depend on their numerical scale and are
therefore converted into partial correlations:
\begin{equation}
\widehat{\rho}_{ij\mid -ij}
=
-
\frac{
\widehat{\Theta}_{ij}
}{
\sqrt{
\widehat{\Theta}_{ii}
\widehat{\Theta}_{jj}
}
},
\label{eq:glasso_partial_correlation}
\end{equation}
where \(-ij\) denotes conditioning on the remaining seven domains.

A partial correlation measures the residual linear association between two
domains after accounting for the other observed domains. A positive value
indicates that the domains tend to increase together after conditioning,
whereas a negative value indicates an inverse conditional association. Its
absolute magnitude describes the strength of the estimated dependency.

We remark that the sign of a partial correlation does not indicate causal direction. For
example, a negative value between Diet and Obesity describes an inverse
conditional association but does not establish whether dietary adherence
causes lower obesity, obesity influences dietary behaviour, or another process
explains the association.

\subsection{Sparse Candidate Skeleton}
\label{subsec:sparse_candidate_skeleton}

The cross-validated Graphical Lasso fit determines the sparse adjacency
support directly. The regularisation parameter $\lambda$ is selected through five-fold
cross-validation. A domain pair is then retained whenever the corresponding
fitted off-diagonal precision entry is non-zero:
\begin{equation}
(X_i,X_j)\in \mathcal{E}_{\mathrm{sparse}}
\quad\Longleftrightarrow\quad
\widehat{\mathbf{\Theta}}_{ij}\neq0.
\label{eq:sparse_nonzero_precision}
\end{equation}
The sign of the partial correlation $\widehat{\rho}_{ij\mid -ij}$, defined in Equation \eqref{eq:glasso_partial_correlation}, indicates the direction of the fitted conditional association, while
its magnitude describes the strength of that association. 

With nine domains, there are
\(\binom{9}{2}=36\) possible undirected domain pairs. The resulting degree of
sparsity is therefore determined by the $L_1$ regularisation selected by
Graphical Lasso, rather than by a manually specified
partial-correlation threshold.
\section{Expert-Derived Background Knowledge}
\label{sec:expert_background_knowledge}

As opposed to the sparse and undirected candidate selection performed by Graphical Lasso, an additional expert cardiovascular DAG provides prior directional knowledge used
by the constrained PC and FCI configurations. It combines biomedical
plausibility with causal ordering. For every expert edge
\begin{equation}
X \rightarrow Y
\in
\mathcal{E}_{\mathrm{expert}},
\end{equation}
the reverse orientation therefore is prohibited
\begin{equation}
Y\rightarrow X
\notin
\mathcal{E}_{\mathrm{expert}},
\label{eq:reverse_expert_forbidden}
\end{equation}
and the overall graph structure must not contain cycles.
Importantly, this restriction does not force the expert edge
\(X\rightarrow Y\) to appear in the discovered graph. PC or FCI may still
remove the corresponding adjacency when the conditional-independence evidence
supports its removal. Expert knowledge therefore restricts inadmissible
directions rather than replacing the statistical discovery process.
The Demographics domain is defined to be a source in the expert DAG and therefore cannot
receive incoming edges from the remaining domains. Conversely, the Outcome domain is defined to be a sink and cannot generate outgoing edges towards the other domains. The complete set of edges $\mathcal{E}_{\mathrm{expert}}$ in the expert DAG used for this study is depicted in Table \ref{tab:expert_directed_structure}.

\begin{table}[htb]
{\small
\begin{tabular}{ll}
\toprule
\textbf{Source domain} & \textbf{Admissible target domain} \\
\midrule
Demographics &\(\rightarrow\) Socioeconomic Status;\\
&\(\rightarrow\) Behavioral;\\
&\(\rightarrow\) Diet;\\
&\(\rightarrow\) Obesity;\\
&\(\rightarrow\) Metabolic;\\
&\(\rightarrow\) Conditions;\\
&\(\rightarrow\) Outcome. \\
\\
Socioeconomic Status &\(\rightarrow\) Behavioral;\\
&\(\rightarrow\) Diet;\\
&\(\rightarrow\) Obesity;\\
&\(\rightarrow\) Metabolic;\\
&\(\rightarrow\) Outcome. \\
\\
Behavioral &\(\rightarrow\) Diet;\\
&\(\rightarrow\) Obesity;\\
&\(\rightarrow\) Metabolic;\\
&\(\rightarrow\) Conditions;\\
&\(\rightarrow\) Outcome. \\
\\
Diet &\(\rightarrow\) Obesity;\\
&\(\rightarrow\) Metabolic;\\
&\(\rightarrow\) Biomarkers;\\
&\(\rightarrow\) Conditions;\\
&\(\rightarrow\) Outcome. \\
\\
Obesity &\(\rightarrow\) Metabolic;\\
&\(\rightarrow\) Biomarkers;\\
&\(\rightarrow\) Conditions;\\
&\(\rightarrow\) Outcome. \\
\\
Metabolic &\(\rightarrow\) Biomarkers;\\
&\(\rightarrow\) Conditions;\\
&\(\rightarrow\) Outcome. \\
\\
Biomarkers &\(\rightarrow\) Conditions;\\
&\(\rightarrow\) Outcome. \\
\\
Conditions  &\(\rightarrow\) Outcome. \\
\\
\end{tabular}}
\caption{Directed relationships in the expert cardiovascular DAG used as prior structural knowledge.}
\label{tab:expert_directed_structure}
\end{table}

We emphasize that this structure allows both direct and indirect pathways between
Mediterranean-diet adherence and ten-year mortality. Potential indirect
pathways may pass through obesity, metabolic dysregulation, biomarkers, and
established clinical conditions. Their inclusion represents prior
admissibility and does not establish that every pathway is supported by the
observed data.
\section{Constraint-Based Causal Structure Learning with PC and FCI}
\label{sec:causal_discovery}

Constraint-based causal discovery is applied to our weight matrix $\mathbf{X}$
using the Peter-Clark (PC) and Fast Causal Inference (FCI)
\cite{spirtes2000cps} algorithms. Both algorithms infer graphical structure from
conditional-independence relations in the observed data. They differ,
however, in the assumptions they make about unmeasured common causes.
PC assumes \emph{causal sufficiency}, meaning that the relevant common causes
of the analysed variables are represented in the observed domain set. Under
the default Markov and faithfulness assumptions, conditional-independence
relations in the data can then be used to constrain the set of causal DAGs
compatible with the observations.
FCI relaxes the causal-sufficiency assumption. It allows observed domains to
share latent common causes that are not explicitly represented in the data.
Consequently, FCI generally produces a more conservative graphical
representation in which some causal directions remain unresolved.
Based on our previous processing steps, we will run both PC and FCI by using our nine domains $\mathcal{V}$ as vertices the following edge sets are constraints.
\squishlist
\item \textbf{Unconstrained}: all pairs of domains (in both directions) are allowed as candidates;
\item \textbf{Expert}: only edges $\mathcal{E}_{\mathrm{expert}}$ in the expert DAG are allowed as candidates;
\item \textbf{Hybrid}: edges $\mathcal{E}_{\mathrm{sparse}} \cup \mathcal{E}_{\mathrm{expert}}$ in either the sparse skeleton or the expert DAG are allowed as candidates.
\squishend

\subsection{Fisher's Z Conditional-Independence Test}
\label{subsec:conditional_independence_testing}

Conditional-independence (CI) testing provides the statistical basis of
constraint-based causal-discovery algorithms such as PC and FCI. Rather than
directly estimating causal effects, these algorithms repeatedly test whether
pairs of variables remain statistically dependent after conditioning on
subsets of the remaining variables
\cite{spirtes2000cps,bareinboim2025causalai}.
Formally, for two domains \(X_i\) and \(X_j\), conditional on a set
\(\mathbf{S}\), the {\em null hypothesis} is
\begin{equation}
H_0:
X_i \perp X_j \mid \mathbf{S},
\end{equation}
against the {\em alternative hypothesis}
\begin{equation}
H_1:
X_i \not\perp X_j \mid \mathbf{S}.
\end{equation}
The statement
\begin{equation}
X_i \perp X_j \mid \mathbf{S}
\end{equation}
means that, after accounting for the variables contained in
\(\mathbf{S}\), knowledge of \(X_i\) provides no additional statistical
information about \(X_j\). Constraint-based causal discovery uses such
conditional-indepen\-dence relations as statistical constraints on the set of
causal structures compatible with the observed data
\cite{cooper1997constraint,spirtes2000cps}.

All causal-discovery configurations in this study use Fisher's \(Z\)
conditional-independence test. The test is based on the estimated partial
correlation
\begin{equation}
\widehat{\rho}_{ij\mid\mathbf{S}},
\end{equation}
which measures the remaining linear association between \(X_i\) and \(X_j\)
after controlling for the variables in \(\mathbf{S}\). When
\(\mathbf{S}=\varnothing\), the partial correlation reduces to the ordinary
Pearson correlation.
Because a correlation coefficient is bounded between \(-1\) and \(1\),
Fisher's transformation is applied:
\begin{equation}
z_{ij\mid\mathbf{S}}
=
\frac{1}{2}
\log
\left(
\frac{1+\widehat{\rho}_{ij\mid\mathbf{S}}}
     {1-\widehat{\rho}_{ij\mid\mathbf{S}}}
\right).
\end{equation}

The transformation maps the bounded correlation coefficient onto the real
line. Under the null hypothesis of zero partial correlation and the
distributional assumptions of the test, the transformed quantity can be used
to construct an approximately standard-normal test statistic
\cite{spirtes2000cps}:
\begin{equation}
T_{ij\mid\mathbf{S}}
=
z_{ij\mid\mathbf{S}}
\sqrt{n-|\mathbf{S}|-3},
\end{equation}
where \(n\) denotes the number of observations and
\(|\mathbf{S}|\) denotes the number of conditioning variables. Under
\(H_0\), we assume that
\begin{equation}
T_{ij\mid\mathbf{S}}
\approx
\mathcal{N}(0,1).
\end{equation}

A two-sided \(p\)-value is then obtained from the standard-normal
distribution. In all discovery experiments conducted in our study, the
significance level is fixed to
\begin{equation}
\alpha_{\mathrm{CI}}=0.05.
\end{equation}
The null hypothesis $H_0$ is therefore rejected when $p \leq \alpha_{\mathrm{CI}}$, and we retain evidence of conditional dependence for the given domain pair. Otherwise, we treat the pair as conditionally independent for causal discovery.

When the null hypothesis of conditional independence is not rejected, the
discovery procedure may remove the tested adjacency. The conditioning set
responsible for this decision is stored as a \emph{separating set}. These
separating sets are subsequently used during collider identification and edge
orientation in constraint-based discovery
\cite{spirtes2000cps}.
For example, suppose that the Behavioral and Conditions
domains are associated marginally but become conditionally independent after
conditioning on the Metabolic domain:
\begin{equation}
\text{Behavioral}
\perp
\text{Conditions}
\mid
\text{Metabolic}.
\end{equation}
Then the Behavioral $\rightarrow$ Conditions edge can then be removed, and
Metabolic is recorded in the corresponding separating set. In this
way, statistical conditional-independence evidence is translated into
constraints on the possible graphical structure.

The size of the conditioning set is also important. As
\(|\mathbf{S}|\) increases, the effective factor
\begin{equation}
n-|\mathbf{S}|-3
\end{equation}
decreases, while progressively higher-order conditional-indepe\-dence tests
must be estimated from the same finite sample. The nine-domain representation
therefore provides a practical advantage by limiting both the dimensionality
of the graph and the size of the conditioning-set search.

Fisher's \(Z\) test relies on a Gaussian partial-correlation model for
conditional-independence testing. This assumption is only approximate for our
domain-level representation, particularly because several
domain scores are bounded and the Outcome domain is binary.
Consequently, the resulting graphs are interpreted as causal hypotheses under
the adopted statistical and causal assumptions rather than as definitive
clinical structures.

\subsection{Peter-Clark (PC) Algorithm}
\label{subsec:pc_algorithm}

The Peter-Clark (PC) algorithm is a constraint-based causal-dis\-covery
procedure that learns graphical structure from conditional-indepen\-dence
relations. Its main stages consist of skeleton discovery, identification of
unshielded colliders, and propagation of edge orientations that are compelled
by the observed independence structure
\cite{spirtes2000cps,bareinboim2025causalai}.
During skeleton discovery, PC first tests unconditional independence between
adjacent domains. It then progressively increases the size of the conditioning
sets. For an adjacent pair \(X_i-X_j\), the algorithm searches for a set
\(\mathbf{S}\) such that
\begin{equation}
X_i \perp X_j \mid \mathbf{S}.
\end{equation}
If such a conditioning set is found according to the adopted CI-test decision
rule, the adjacency \(X_i-X_j\) is removed, and the corresponding set is stored
as
\begin{equation}
\operatorname{Sep}(X_i,X_j).
\end{equation}
Once no further adjacencies can be removed, PC proceeds to edge orientation.
It first examines \emph{unshielded triples} of the form:
\begin{equation}
X_i-X_k-X_j
\qquad\text{ with }
X_i\not\sim X_j,
\end{equation}
where \(X_k\) is adjacent to both outer variables, while \(X_i\) and \(X_j\)
are not adjacent.
If the middle variable \(X_k\) is not contained in the separating set of the
outer variables,
\begin{equation}
X_k
\notin
\operatorname{Sep}(X_i,X_j),
\end{equation}
then the triple is oriented as a collider:
\begin{equation}
X_i
\rightarrow
X_k
\leftarrow
X_j.
\end{equation}
This separating-set criterion is a fundamental orientation step in the PC
algorithm \cite{spirtes2000cps}.

After collider identification, orientation rules are repeatedly applied to
propagate additional directions without introducing unsupported new
colliders or directed cycles. Where background knowledge is supplied, the
corresponding directional restrictions are also respected during discovery.
The main PC procedure used in this study is summarised in Algorithm \ref{alg:pc}.

\begin{algorithm}[htbp]
\caption{PC causal-discovery procedure}
\label{alg:pc}
\begin{algorithmic}[1]

\Require\\ 
Weight matrix \(\mathbf{X}\)\\ 
Candidate edges \(\mathcal{E}\)\\
Significance level \(\alpha_{\mathrm{CI}}\)

\Ensure CPDAG \(\mathcal{G}_{\mathrm{PC}}\)

\State Initialise an undirected graph \(\mathcal{G}_{\mathrm{PC}}\) from candidate edges \(\mathcal{E}\)
\State Set conditioning-set size \(\ell \gets 0\)

\While{eligible adjacent pairs remain}
    \For{each adjacent pair \(X_i-X_j\) in \(\mathcal{E}\)}
        \For{each eligible conditioning set
        \(\mathbf{S}\) with \(|\mathbf{S}|=\ell\)}

            \State Test
            \(X_i\perp X_j\mid\mathbf{S}\)
            using Fisher's \(Z\) using \(\mathbf{X}\) at \(\alpha_{\mathrm{CI}}\)

            \If{\(p>\alpha_{\mathrm{CI}}\)}
                \State Remove \(X_i-X_j\)
                \State Store
                \(\mathbf{S}\) as
                \(\operatorname{Sep}(X_i,X_j)\)
                \State \textbf{break}
            \EndIf

        \EndFor
    \EndFor

    \State \(\ell\gets\ell+1\)

\EndWhile

\For{each unshielded triple \(X_i-X_k-X_j\)}

    \If{\(X_k\notin\operatorname{Sep}(X_i,X_j)\)}
        \State Orient
        \(X_i\rightarrow X_k\leftarrow X_j\)
    \EndIf

\EndFor
\State \Return \(\mathcal{G}_{\mathrm{PC}}\)
\end{algorithmic}
\end{algorithm}

The implementation uses the order-stable form of PC available in the
{\tt causal-learn} library, which reduces sensitivity of skeleton
discovery to the ordering of variables in the input matrix
\cite{zheng2024causallearn}.
Under the standard assumptions of PC, the formal graphical output is a
\emph{completed partially directed acyclic graph} (CPDAG). A CPDAG represents
the Markov equivalence class of DAGs that imply the same set of conditional
independence relations. Directed edges correspond to orientations that are
shared across the equivalence class, whereas undirected edges represent
directions that cannot be uniquely determined from the available
observational information \cite{spirtes2000cps,bareinboim2025causalai}.
Consequently, the output of PC is not interpreted as a uniquely identified
causal DAG. If a fully directed acyclic graph is required for a subsequent
causal-effect analysis, selecting such a projection introduces additional
structural assumptions beyond those identified by the CPDAG itself.

\subsection{Fast Causal Inference (FCI)}
\label{subsec:fci_algorithm}

Fast Causal Inference (FCI) extends constraint-based causal discovery to
settings in which \emph{causal sufficiency} cannot be assumed. In particular,
FCI allows observed variables to share unmeasured common causes, making it
more appropriate than PC when latent confounding may be present
\cite{spirtes2000cps}.
Like PC, FCI initially uses conditional-independence tests to remove
unsupported adjacencies and records the corresponding separating sets.
However, because latent common causes may be present, local adjacency-based
conditioning sets alone are not always sufficient to identify all relevant
conditional independencies.
FCI therefore performs additional searches over possible separating sets and
uses a richer set of graphical orientation rules. These additional steps are
designed to distinguish ancestral relations that can be supported by the
observed independencies from relations whose orientation remains unresolved
because of possible latent variables
\cite{spirtes2000cps}.
A simplified representation of the procedure used in this study is depicted in Algorithm \ref{alg:fci}.
\begin{algorithm}[htbp]
\caption{FCI causal-discovery procedure}
\label{alg:fci}
\begin{algorithmic}[1]

\Require\\
Weight matrix \(\mathbf{X}\)\\ 
Candidate edges \(\mathcal{E}\)\\
Significance level \(\alpha_{\mathrm{CI}}\)

\Ensure PAG \(\mathcal{G}_{\mathrm{FCI}}\)

\State Initialise graph \(\mathcal{G}_{\mathrm{FCI}}\) from candidate edges \(\mathcal{E}\)

\State Perform Fisher's \(Z\) cond.-indep. tests using \(\mathbf{X}\) at \(\alpha_{\mathrm{CI}}\)
\State Remove edges supported by conditional independence
\State Store the corresponding separating sets

\State Identify candidate unshielded colliders

\State Search additional possible separating sets required by FCI
\State Remove further edges supported by these tests

\State Re-evaluate collider orientations using the updated separating sets

\State Apply PAG orientation rules until no further valid orientation is possible

\State \Return \(\mathcal{G}_{\mathrm{FCI}}\)
\end{algorithmic}
\end{algorithm}

The formal output of FCI is a \emph{partial ancestral graph} (PAG). A PAG
represents an equivalence class of causal structures that is compatible with
the observed conditional independencies while allowing for latent common
causes \cite{spirtes2000cps,bareinboim2025causalai}.
The principal endpoint forms considered in the interpretation are
\begin{equation}
X\rightarrow Y,
\qquad
X\leftrightarrow Y,
\qquad
X\circ\!-\!\circ Y,
\qquad
X\circ\!\rightarrow Y.
\end{equation}
A tail endpoint is compatible with an ancestral relation from that endpoint,
whereas an arrowhead excludes ancestry in the opposite direction. A circle
endpoint indicates that the endpoint orientation is not uniquely determined
within the PAG equivalence class. A bidirected relation
\begin{equation}
X\leftrightarrow Y
\end{equation}
is compatible with the presence of latent confounding between \(X\) and
\(Y\), although the graphical mark itself should be interpreted within the
full PAG rather than as direct proof of a specific unmeasured variable
\cite{spirtes2000cps}.
In the implementation used in our work, no additional finite
user-specified limit is imposed on conditioning-set depth or on the path
length examined during the FCI search. The effective complexity of the
procedure is nevertheless bounded in practice by the nine-domain
representation and the available sample size
\cite{zheng2024causallearn}.

PC and FCI therefore share the same Fisher's \(Z\)
conditional-independence test in this study but differ in their causal
assumptions and graphical outputs. PC assumes causal sufficiency and returns a
CPDAG, whereas FCI permits latent common causes and returns a PAG
\cite{spirtes2000cps}.
We therefore use FCI as a robustness analysis for the
causal-sufficiency assumption underlying PC. Agreement between PC and FCI can
provide additional support for structural relations that are comparatively
stable across these assumptions, whereas disagreement highlights relations
whose interpretation is sensitive to the possibility of latent confounding.

\section{Experimental Results}
\label{sec:experimental_results}

\subsection{Domain-Level Causal Discovery}

\subsubsection{Sparse Conditional-Dependency Results}
\label{subsec:full_sparse_results}

\begin{figure}[htbp]
\centering
\includegraphics[width=1.1\columnwidth]{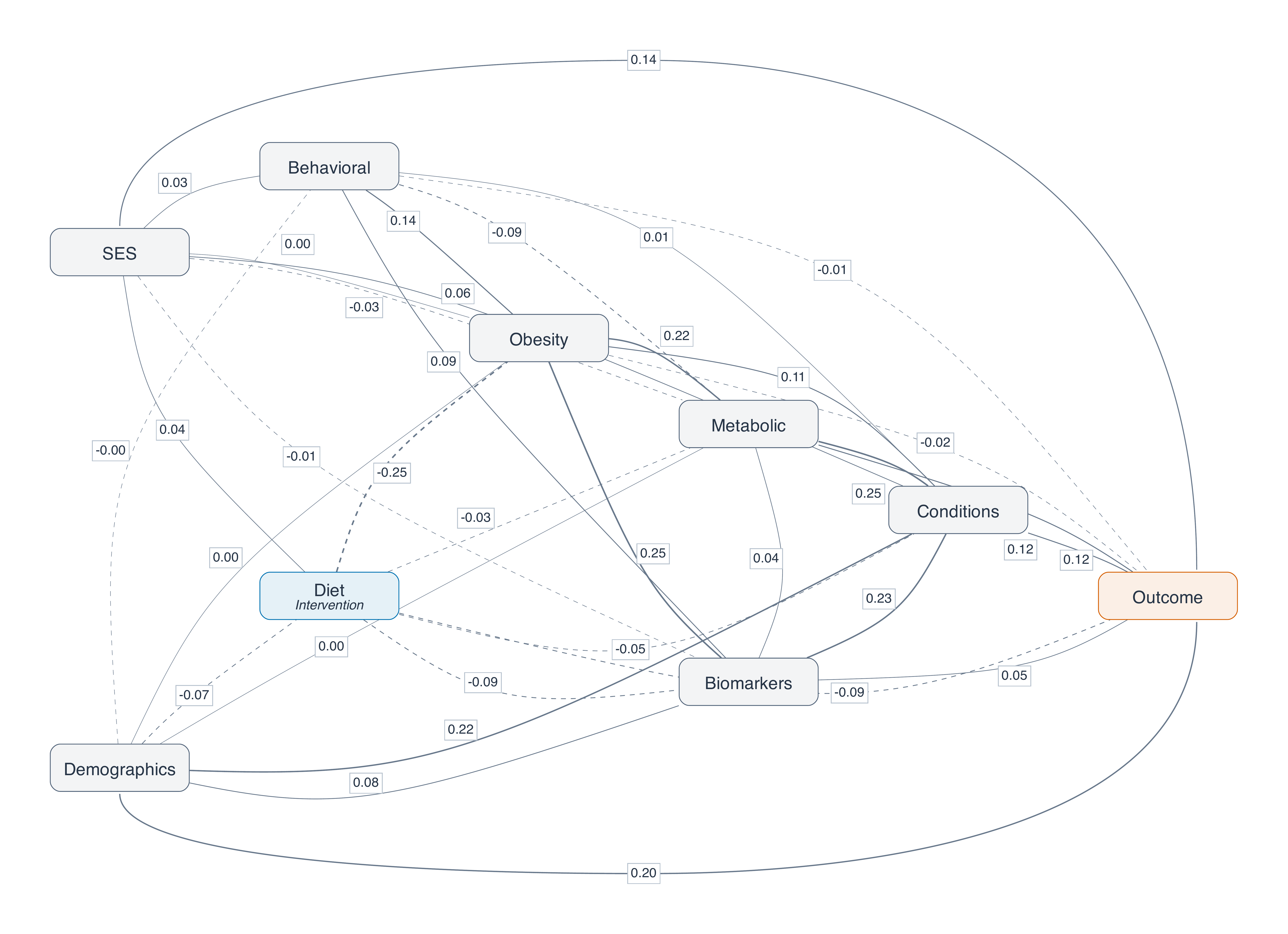}
\caption{Cross-validated Graphical Lasso conditional-dependency network in the contrastive cohort. All 34 non-zero precision pairs are shown. Edge width reflects absolute partial-correlation magnitude; dashed edges denote negative partial correlations. The graph is undirected and does not imply causal direction.}
\label{fig:full_glasso_skeleton}
\end{figure}

Graphical Lasso was applied to the standardised $1,833\times9$ weight matrix $\mathbf{X}$.
Five-fold cross-validation selected $\lambda_{\mathrm{GL}}=0.012440$.
No secondary partial-correlation threshold was applied. All non-zero
off-diagonal precision entries were retained, thus producing 34 of the 36
possible domain pairs as shown in Figure \ref{fig:full_glasso_skeleton} and Table \ref{tab:full_glasso_edges}.

\begin{table}[htb]
\centering
\caption{Strongest Graphical Lasso partial correlations in the contrastive cohort. Edge inclusion itself is based on non-zero precision entries.}
\label{tab:full_glasso_edges}
\begin{tabular}{llr}
\hline
\textbf{Domain 1} & \textbf{Domain 2} & \textbf{Partial correlation} \\
\hline
Diet & Obesity & -0.252 \\
Obesity & Biomarkers & 0.250 \\
Metabolic & Conditions & 0.250 \\
Biomarkers & Conditions & 0.226 \\
Demographics & Conditions & 0.222 \\
Obesity & Metabolic & 0.218 \\
Demographics & Outcome & 0.197 \\
SES & Outcome & 0.143 \\
Behavioral & Obesity & 0.137 \\
Conditions & Outcome & 0.121 \\
Metabolic & Outcome & 0.115 \\
Obesity & Conditions & 0.115 \\
Behavioral & Biomarkers & 0.092 \\
Diet & Outcome & -0.091 \\
Diet & Biomarkers & -0.090 \\
Behavioral & Metabolic & -0.087 \\
Demographics & Biomarkers & 0.076 \\
\hline
\end{tabular}
\end{table}

The Diet $-$ Obesity undirected edge thus provides the strongest inverse Diet-related dependency. The contrastive-cohort fit retained 34 of 36 possible pairs, so the cross-validated sparse layer is nearly complete in this sample. Consequently, after union with the 32-pair expert skeleton, the revised hybrid candidate set contains again all 36 domain pairs, however retaining only directed edges. In the contrastive cohort, hybrid restriction therefore comes from expert-derived directionality and PC/FCI conditional-independence testing rather than exclusion of candidate pairs.
The full set of 34 retained pairs forms the undirected statistical support
layer for the revised hybrid candidate structure. Smaller partial correlations
are retained when their corresponding precision entries remain non-zero under
the cross-validated regularisation.

\subsubsection{Comparison of Discovery Configurations}
\label{subsec:full_discovery_results}

PC and FCI were evaluated under unconstrained, expert-constrained, and hybrid
configurations as summarised in Table \ref{tab:full_discovery_summary}.

\begin{table}[htbp]
\centering
\caption{Causal-discovery results in the contrastive cohort.}
\label{tab:full_discovery_summary}
\begin{tabular}{llrr}
\toprule
\textbf{Configuration} &
\textbf{Algorithm} &
\textbf{Directed} &
\textbf{Reduced} \\
& & \textbf{edges} &
\textbf{edges} \\
\midrule
Unconstrained & PC  & 20 & 9 \\
Unconstrained & FCI & 10 & 6 \\
Expert & PC  & 20 & 9 \\
Expert & FCI & 19 & 9 \\
Hybrid & PC  & 20 & 9 \\
Hybrid & FCI & 19 & 9 \\
\bottomrule
\end{tabular}
\end{table}

The expert-constrained and hybrid results were identical within each
algorithm. This is expected because Graphical Lasso retained 34 of the 36
possible pairs and the union with the 32-edge expert skeleton contained all 36
domain pairs. The hybrid configuration therefore did not
restrict the initial adjacency space beyond the expert-constrained
configuration; the distinction lies in documenting sparse support.
Hybrid PC produced 20 directed relationships, whereas the
hybrid FCI projection contained 19. The only directed relationship present in
PC but absent from FCI projection was given by
Socioeconomic Status $\rightarrow$ Conditions.

\begin{figure}[htb]
    \centering      
    \begin{subfigure}{\columnwidth}
    \centering
    \includegraphics[width=1.1\columnwidth]{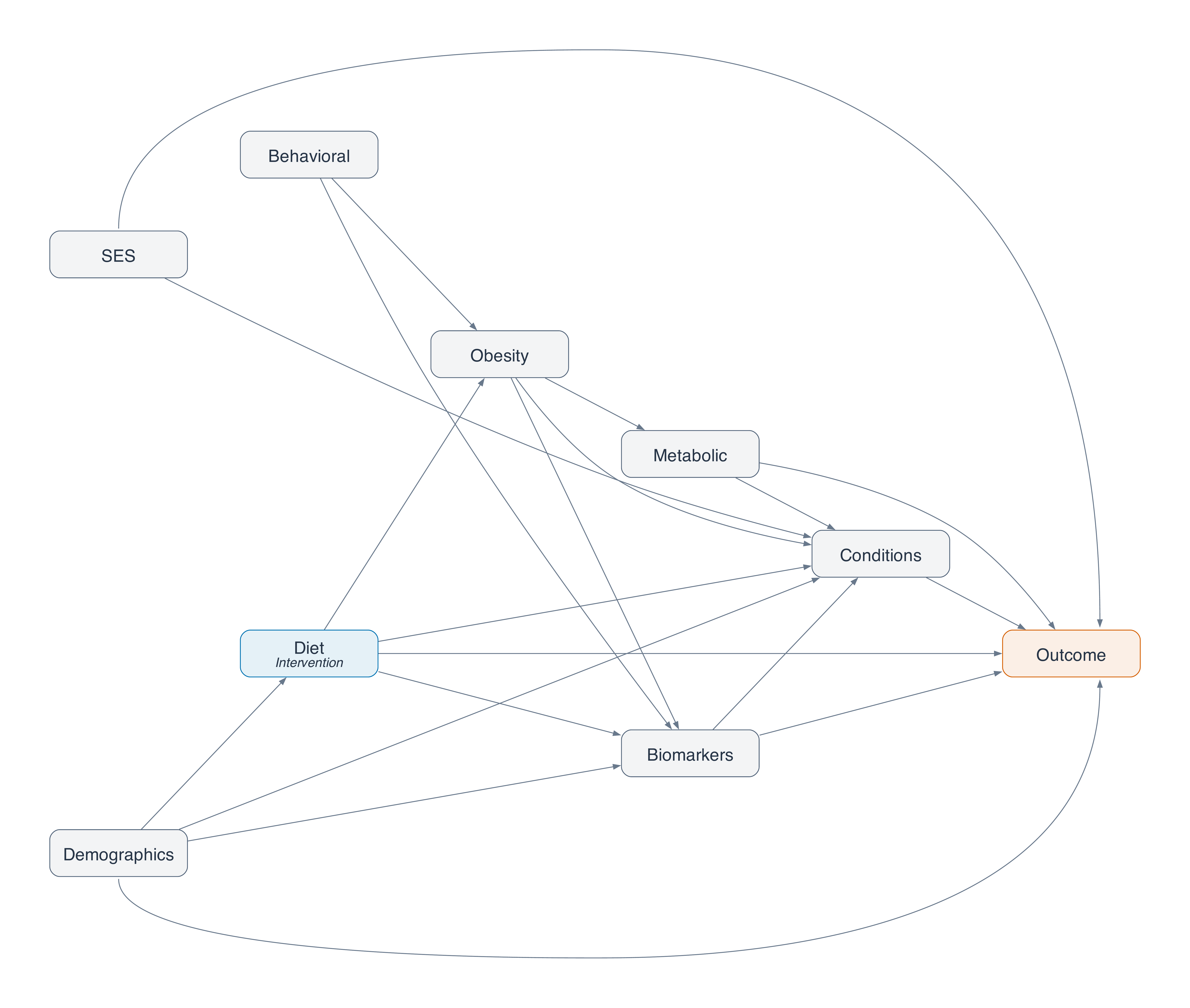}
        \caption{Hybrid PC directed structure with 20 edges.}
    \end{subfigure}
    \vspace{0.6cm}
    \begin{subfigure}{\columnwidth}
    \centering
        \includegraphics[width=1.1\columnwidth]{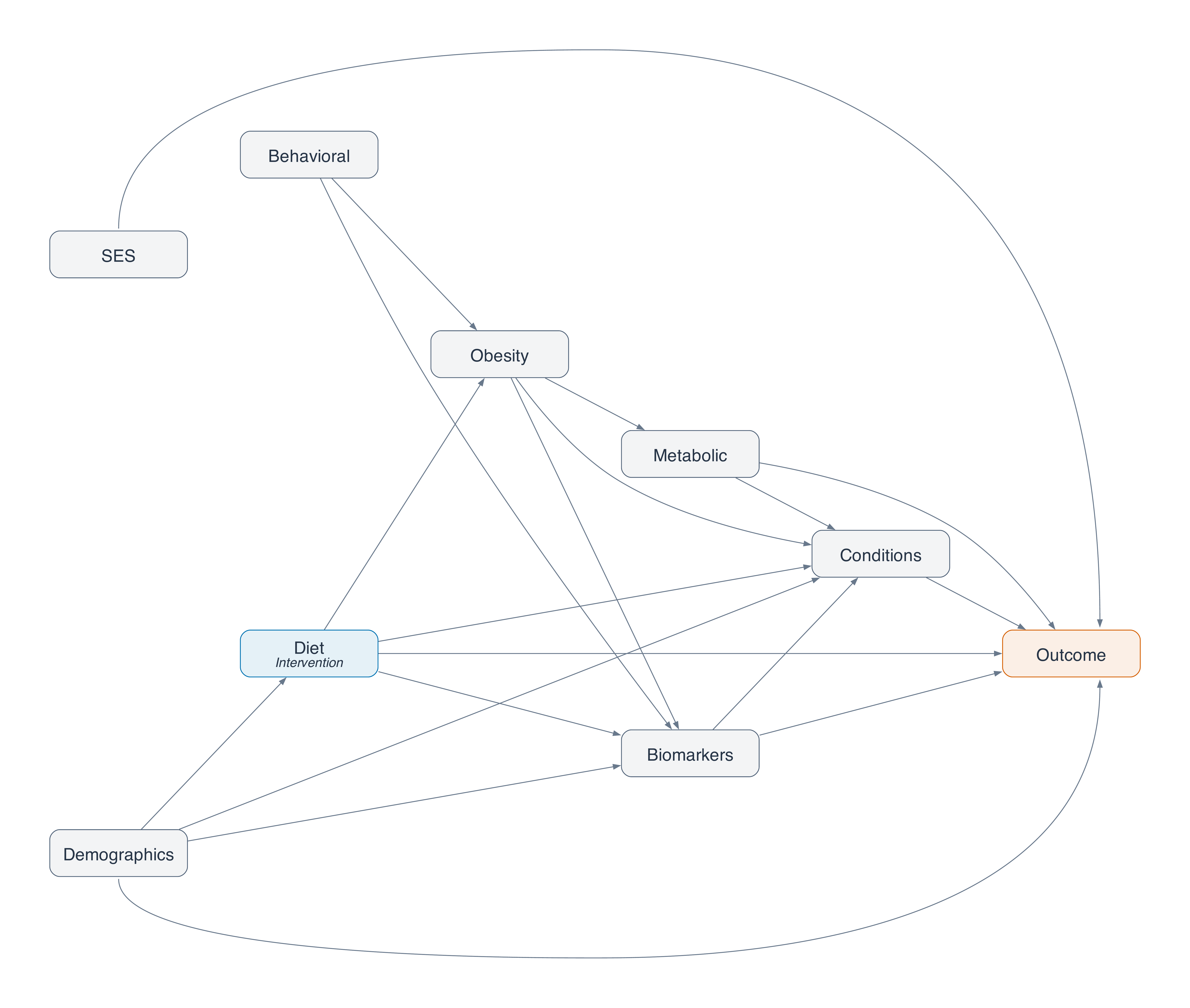}        
        \caption{Hybrid FCI projection with 19 edges.}
    \end{subfigure}    
    \caption{Contrastive-cohort hybrid PC and FCI results. The directed projections
    agree on 19 relationships; PC additionally contains
    Socioeconomic Status\(\rightarrow\)Conditions. The FCI panel displays only fully directed
    relationships from the complete PAG.}
    \label{fig:full_hybrid_graphs}
\end{figure}

\subsubsection{Observed Diet-Mortality Association}
\label{subsec:full_tertile_results}


Observed mortality decreased across Mediterranean-diet adherence
tertiles as shown in Table \ref{tab:full_tertile_results}.
The overall association was strongly significant under a $\chi^2$ test with 2 degrees of freedom:
\[
\chi^2(2)=121.63 \qquad\text{ with } p<0.001.
\]
To assess whether this association is ordinal (i.e., whether a stronger
Diet adherence is indeed associated with lower mortality), a logistic model was fitted for
ten-year mortality on the tertile scores $s\in\{0,1,2\}$
(lowest, middle, highest). The estimated odds ratio ($\widehat{OR}$) per tertile step was
\[
\widehat{OR}_{\mathrm{contr.}}=0.159 \qquad\text{with }
95\%\,CI=[0.102,0.248].
\]
This pattern is however observational and is not itself interpreted as an
intervention effect. 

\begin{table}[htbp]
\centering
\caption{Observed ten-year all-cause mortality across Mediterranean-diet
adherence tertiles (contrastive cohort).}
\label{tab:full_tertile_results}
\begin{tabular}{lrrrr}
\toprule
\textbf{Tertile} &
\textbf{Participants} &
\textbf{Deaths} &
\textbf{Mortality} &
\textbf{Median Diet} \\
\midrule
Lowest  & 611 & 82 & \(13.42\%\) & 0.4298 \\
Middle  & 611 & 11 & \(1.80\%\)  & 0.4688 \\
Highest & 611 & 4  & \(0.65\%\)  & 0.5080 \\
\bottomrule
\end{tabular}
\end{table}

\subsubsection{Causal Effect Estimation}
\label{subsec:full_effect_results}


To move from the association discussed in the previous section to a causal
contrast, the Diet score was
treated as the intervention variable ($T$), ten-year all-cause mortality as the outcome ($Y$), and the contrastive-cohort hybrid PC graph was used to find
the set of confounders $\mathcal{Z}$ to adjust for; the backdoor criterion implemented in {\tt DoWhy} then identified 
\begin{equation}
\mathcal{Z}
=
\{\text{Demographics}\}
\end{equation}
as the adjustment set.

The intervention contrasted the first and third quartiles ($Q_1$, $Q_3$) of the
continuous Diet score, a conventional choice for a continuous exposure that is
robust to extreme values. By construction, $Q_1$ lies in the lowest and $Q_3$
in the highest adherence tertile of Table~\ref{tab:full_tertile_results}:
\begin{equation}
t_0=0.444444,\qquad
t_1=0.496340\qquad
\text{ with }\Delta T=t_1-t_0=0.051896 .
\end{equation}
Mortality risk was estimated with the
\texttt{generalized\_linear\_model} estimator (logistic link) of {\tt DoWhy}, thus regressing $Y$
on $T$ and $\mathcal{Z}$. The difference between the predicted risks at $t_1$
and $t_0$, averaged over all participants, yielded the average treatment
effect in terms of risk difference. The estimates and their confidence intervals (by percentile
bootstrap with 1,000 replications) are reported in
Table~\ref{tab:full_effect_estimates}.
\begin{table}[htbp]
\centering
\caption{Marginal Mediterranean-diet risk estimates in the
contrastive cohort. The 95\% confidence intervals are percentile
bootstrap intervals based on 1,000 replications.}
\label{tab:full_effect_estimates}
\begin{tabular}{lrr}
\toprule
\textbf{Measure} &
\textbf{Estimate} &
\textbf{95\% bootstrap CI} \\
\midrule
Risk at lower adherence, \(Q_1\) & 0.043770 & [0.033740, 0.053568] \\
Risk at higher adherence, \(Q_3\) & 0.033089 & [0.024427, 0.042956] \\
Risk difference, \(Q_3-Q_1\) & -0.010681 & [-0.013287, -0.007659] \\
Risk ratio, \(Q_3/Q_1\) & 0.755972 & [0.691433, 0.828204] \\
Odds ratio, \(Q_3\) versus \(Q_1\) & 0.716043 & [0.648806, 0.795234] \\
\bottomrule
\end{tabular}
\end{table}

The estimated risk difference ($\widehat{RD}$) was therefore
\begin{equation}
\widehat{\mathrm{RD}}_{\mathrm{contr.}}
=
-0.010681
\qquad\text{ with }
95\%\ \mathrm{CI}
=
[-0.013287,-0.007659],
\end{equation}
corresponding to approximately a 1.07 percentage-point lower
marginal mortality risk at \(Q_3\) compared with
\(Q_1\). The graph-adjusted estimate thus preserved the protective pattern of the
observational data: higher Diet adherence corresponded to lower mortality.

These estimates remain conditional on the selected hybrid PC graph,
Demographics adjustment, outcome-model specification, and the causal
identification assumptions. They describe the out\-come-selected contrastive
cohort and should not automatically be interpreted as mortality risks for the entire ATTICA population.

\subsection{Biomarker-Level Causal Discovery}
\label{sec:within_biomarker_analysis}

The main domain-level analysis represents inflammatory, lipid, oxidative,
and renal measurements through a single aggregated Biomarkers score. This
abstraction improves tractability and allows the biomarkers to be positioned
within the broader cardiovascular system, but it necessarily conceals
relationships among the individual laboratory measurements.
To examine this loss of resolution, a complementary causal-discovery analysis
was performed on the 18 primary biomarker variables in the contrastive cohort (\(n=1,833\)).
\msnote{Updated to contrastive.}
The analysed variables were
\begin{equation}
\begin{aligned}
\{&
\text{IL-6},\text{CRP},\text{WBC},\text{SAA},
\text{Fibrinogen},\text{TNF-}\alpha,\text{Hcy},\\
&
\text{Cholesterol},\text{LDL},\text{HDL},\text{TGL},
\text{ApoA1},\text{ApoB},\text{ox-LDL},\\
&
\text{Creatinine},\text{Creatinine clearance},
\text{Urea},\text{Uric acid}
\}.
\end{aligned}
\end{equation}
Here, SAA denotes serum amyloid A and corresponds to the implementation
variable \texttt{amiloide}. Six additional trace variables generated during
biomarker feature engineering were retained for validation but were not used
as causal-discovery nodes.

\subsubsection{Biomedical Interpretation of the Analysed Biomarkers}
\label{subsec:biomarker_meaning}

The 18 measurements represent several interacting physiological processes,
including inflammatory signalling, acute-phase activity, lipid metabolism,
oxidative processes, and renal or systemic function. Their principal
interpretations are summarised in Table~\ref{tab:biomarker_meaning}.
Several biomarkers participate in more than one biological process.
Consequently, the categories below indicate their principal analytical role
and should not be interpreted as mutually exclusive physiological
classifications.
The biomedical descriptions in
Table~\ref{tab:biomarker_meaning} provide context for interpretation but do
not determine the discovered relationships. Edge selection remains based on
conditional-independence evidence together with the directional background
assumptions described below.

\begin{table*}
\caption{Biomedical interpretation of the 18 variables used in the
biomarker-level causal-discovery experiment.
}
\label{tab:biomarker_meaning}
\resizebox{\textwidth}{!}{
\begin{tabular}{llll}
\toprule
\multicolumn{2}{l}{\textbf{Tier / Biomarker}} & \textbf{Principal role} & \textbf{Biomedical interpretation} \\
\midrule
$\mathcal{T}_1$: Inflammatory signalling & IL-6 & Inflammatory cytokine &
Interleukin-6 is a pro-inflammatory signalling cytokine involved in systemic
immune activation and induction of the acute-phase response. \\
 & TNF-\(\alpha\) & Inflammatory cytokine &
Tumour necrosis factor-alpha is a pro-inflammatory cytokine involved in
immune, endothelial, and inflammatory signalling. \\ \\
\midrule
$\mathcal{T}_2$: Acute-phase activity & CRP & Acute-phase marker &
C-reactive protein is a liver-derived acute-phase protein whose circulating
concentration increases during systemic inflammation. \\
 & SAA & Acute-phase marker &
Serum amyloid A is an acute-phase protein that rises during inflammatory
responses. It corresponds to the implementation variable \texttt{amiloide}. \\
 & WBC & Inflammatory / immune marker &
White-blood-cell count reflects circulating immune-cell abundance and
provides a general indicator of systemic immune and inflammatory activity. \\
 & Fibrinogen & Inflammatory / coagulation marker &
Fibrinogen is both a coagulation protein and an acute-phase reactant,
providing a link between inflammatory and haemostatic processes. \\ \\
\midrule
$\mathcal{T}_3$: Lipid metabolism & Total cholesterol & Lipid marker &
Total cholesterol represents cholesterol carried collectively by the major
circulating lipoprotein fractions. \\
 & LDL & Atherogenic lipid marker &
Low-density lipoprotein transports cholesterol to peripheral tissues, and
higher concentrations generally indicate greater atherogenic burden. \\
 & HDL & Protective lipid marker &
High-density lipoprotein participates in reverse cholesterol transport.
Because higher HDL is generally favourable, its direction was reversed
during risk-orientation of Biomarkers. \\
 & TGL & Lipid / metabolic marker &
Triglycerides are circulating energy-rich lipids carried mainly in
triglyceride-rich lipoproteins and contribute to lipid and metabolic burden. \\
 & ApoA1 & Protective lipoprotein marker &
Apolipoprotein A1 is the principal protein component of HDL and is closely
related to HDL-mediated lipid transport. Its direction was reversed before
risk-oriented domain aggregation. \\
 & ApoB & Atherogenic lipoprotein marker &
Apolipoprotein B is the main structural protein of atherogenic lipoprotein
particles and reflects their circulating particle burden. \\ \\
\midrule
$\mathcal{T}_4$: Oxidative processes & ox-LDL & Oxidative lipid marker &
Oxidised LDL represents LDL particles modified by oxidative processes,
linking lipid burden with oxidative and atherosclerotic mechanisms. \\ \\
\midrule
$\mathcal{T}_5$: Renal or systemic function & Creatinine & Renal marker &
Creatinine is a metabolic waste product whose circulating concentration is
commonly used as an indicator of renal filtration. \\
 & Creatinine clearance & Renal-function marker &
Creatinine clearance estimates renal filtration capacity. Higher values
generally indicate better renal function and were therefore reversed during
risk-oriented domain aggregation. \\
 & Urea & Renal / metabolic marker &
Urea is a nitrogenous product of protein metabolism cleared predominantly
through the kidneys and provides information about renal and systemic
metabolic status. \\
 & Uric acid & Renal / metabolic marker &
Uric acid is the final product of purine metabolism. Its circulating level
depends partly on renal excretion and is also related to metabolic and
oxidative processes. \\
 & Homocysteine (Hcy) & Vascular / systemic marker &
Homocysteine is an amino-acid intermediate whose elevated concentration has
been associated with endothelial dysfunction and vascular risk. \\ \\
\bottomrule
\end{tabular}}
\end{table*}

\subsubsection{Biological Background Knowledge and Discovery Design}
\label{subsec:biomarker_discovery_design}

The biomarker measurements were median-imputed and standardised before causal
discovery. PC and FCI were then applied using Fisher's \(Z\)
conditional-independence test using again $\alpha_{\mathrm{CI}}=0.05$.
The PC analysis used the order-stable implementation, while FCI was run
without an additional finite user-specified depth or path-length restriction.
Because all biomarker measurements were obtained at baseline, measurement
time alone could not provide a temporal ordering. Instead, biological
background knowledge was represented through five simplified directional
tiers (in analogy to our previous domain-based representation):
\begin{equation}
\begin{aligned}
\mathcal{T}_1 &=
\{\text{IL-6},\text{TNF-}\alpha\},\\
\mathcal{T}_2 &=
\{\text{CRP},\text{Fibrinogen},\text{WBC},\text{SAA}\},\\
\mathcal{T}_3 &=
\{\text{Cholesterol},\text{LDL},\text{HDL},
\text{TGL},\text{ApoA1},\text{ApoB}\},\\
\mathcal{T}_4 &=
\{\text{ox-LDL}\},\\
\mathcal{T}_5 &=
\{\text{Creatinine},\text{Creatinine clearance},
\text{Urea},\text{Uric acid},\text{Hcy}\},
\end{aligned}
\end{equation}
with the assumed ordering:
\begin{equation}
\mathcal{T}_1
\prec
\mathcal{T}_2
\prec
\mathcal{T}_3
\prec
\mathcal{T}_4
\prec
\mathcal{T}_5.
\end{equation}
\msnote{added names + rationale for tiers}
The background knowledge thus prohibited arrows from a later tier to an earlier tier. It did
not require an adjacency between variables and did not impose a direction between
variables assigned to the same tier. The order follows established evidence (Table~\ref{tab:biomarker_meaning} lists the
biomarkers of each tier and their biomedical roles): cytokines
induce hepatic acute-phase proteins \citep{gabay1999acute} and oxidised LDL derives from
native lipoproteins \citep{steinberg2009ldl}, whereas inflammation and lipids influence
each other \citep{khovidhunkit2004effects,tall2015cholesterol}, so the order of
$\mathcal{T}_2$ and $\mathcal{T}_3$ simplifies a mutual relation. This ordering is therefore a modelling
abstraction of biologically plausible upstream-to-downstream relationships rather than an
observed temporal hierarchy or a claim that all biomarkers follow one fixed physiological
sequence. 

\subsubsection{PC and FCI Results}
\label{subsec:biomarker_results}

\msnote{Updated to contrastive; associations match, directions only weakly}

PC produced 32 fully directed relationships. After transitive reduction,
22 relationships remained. FCI produced 22 fully directed relationships,
of which 19 remained after transitive reduction.
In both directed representations, transitive reduction removed
\begin{equation}
\text{IL-6}\rightarrow\text{Fibrinogen},
\end{equation}
because the same reachability relation was represented through:
\begin{equation}
\text{IL-6}
\rightarrow
\text{CRP}
\rightarrow
\text{Fibrinogen},
\end{equation}
and in the reduced PC graph through:
\begin{equation}
\text{IL-6}
\rightarrow
\text{IL-6}
\rightarrow
\text{SAA}
\rightarrow\text{CRP}.
\end{equation}

\begin{table}[htbp]
\centering
\caption{Summary of within-biomarker causal-discovery results in the contrastive cohort ($n=1{,}833$).}
\label{tab:biomarker_summary}
\begin{tabular}{lrr}
\toprule
\textbf{Directed representation} &
\textbf{Directed edges} &
\textbf{Reduced edges} \\
\midrule
PC  & 32 & 22 \\
FCI & 22 & 19 \\
\bottomrule
\end{tabular}
\end{table}

\begin{figure}[htb]
    \centering
    \includegraphics[
        width=0.95\columnwidth,
        keepaspectratio
    ]
{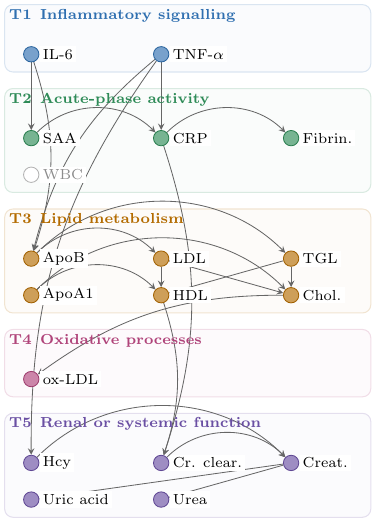}
    \caption{Transitive-reduced fully directed relationships extracted from the PC output in the contrastive cohort.}
    \label{fig:biomarker_pc}
\end{figure}

\begin{figure}[htb]
    \centering
    \includegraphics[
        width=0.95\columnwidth,
        keepaspectratio
    ]{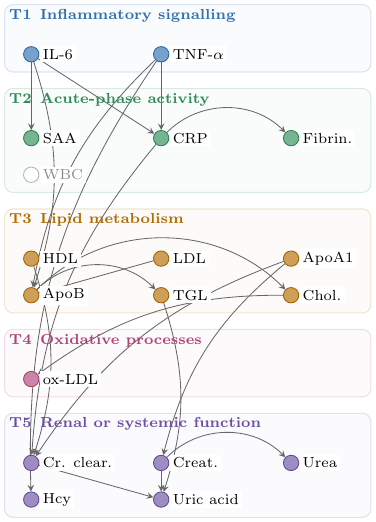}
    \caption{Transitive-reduced fully directed relationships extracted from the FCI output in the contrastive cohort. 
    Only fully directed relationships from the FCI PAG are displayed; unresolved endpoint structures are omitted.}
    \label{fig:biomarker_fci}
\end{figure}

Again, the PC and FCI associations match very closely (at least in an undirected manner), as they share 32 of their 33 adjacencies. The algorithms however differ in directing some biomarker pairs, mostly within
tiers (for example, LDL and ApoB, or the lipid and renal pairs). This reflects the specific
cohort, but also pairs without an unambiguous causal direction, which the data
alone do not resolve. FCI retained an overall smaller set of fully resolved directions when possible
latent common causes were allowed.
Figures~\ref{fig:biomarker_pc} and~\ref{fig:biomarker_fci} show the reduced
fully directed PC and FCI relationships, respectively, over the contrastive ATTICA cohort.

\subsubsection{Interpretation of the Biomarker Structure}
\label{subsec:biomarker_interpretation}

The reduced structures reveal several relationships that are hidden when the
18 measurements are represented by the single Biomarkers domain. The main
patterns can be interpreted through inflammatory, lipid-related, and
renal/systemic components.

\smallskip
\noindent\textbf{Inflammatory and Acute-Phase Structure.}
Both PC and FCI retained the edges
\begin{equation}
\text{TNF-}\alpha\rightarrow\text{CRP},
\qquad
\text{IL-6}\rightarrow\text{SAA},
\qquad
\text{CRP}\rightarrow\text{Fibrinogen}.
\end{equation}
The first two relationships link inflammatory signalling cytokines with acute-phase proteins,
which aligns with previous results of \citep{heinrich1990interleukin,heinrich2003principles,gabay1999acute}.
The third links two acute-phase reactants of the same tier ($\mathcal{T}_2$) and may reflect
shared acute-phase regulation, which in turn aligns with \citep{gabay1999acute}.

\smallskip
\noindent\textbf{Connections Between Inflammation and Lipid Burden.}
Both algorithms retained
\begin{equation}
\begin{aligned}
\text{TNF-}\alpha&\rightarrow\text{ApoB},
&\qquad
\text{IL-6}&\rightarrow\text{ApoB},
\\
\text{ApoB}&\rightarrow\text{TGL},
&\qquad
\text{Cholesterol}&\rightarrow\text{ox-LDL}.
\end{aligned}
\end{equation}
The first two relationships link inflammatory cytokines with ApoB, a marker of the burden of
ApoB-containing particles (in line with \citep{khovidhunkit2004effects,tall2015cholesterol}).
$\text{ApoB}\rightarrow\text{TGL}$ links ApoB with triglycerides within the lipid tier
($\mathcal{T}_3$), and $\text{Cholesterol}\rightarrow\text{ox-LDL}$ links total cholesterol with
oxidatively modified LDL ($\mathcal{T}_3\rightarrow\mathcal{T}_4$; in line with
\citep{steinberg2009ldl}).

\smallskip
\noindent\textbf{Renal and Systemic Structure.}
Both algorithms retained
\begin{equation}
\begin{aligned}
\text{Creatinine}&\rightarrow&\{\text{Urea},\text{Uric acid}\},
\qquad
\text{CRP}&\rightarrow\text{Creat. clear.},
\\
\text{HDL}&\rightarrow&\text{Creat. clear.}, 
\qquad
{\text{TNF-}\alpha}&\rightarrow\text{Hcy}.
\end{aligned}
\end{equation}
Creatinine, urea and uric acid are all markers of renal function or excretion, so their
association is clinically interpretable at the measurement level.
Inflammation and dyslipidaemia are found associated with reduced kidney function, which aligns with
\citep{fox2010relation,schaeffner2003cholesterol}, and which fits the arrows into creatinine
clearance; their direction is set by the tier order. TNF-$\alpha\rightarrow$Hcy links the
upstream inflammatory tier ($\mathcal{T}_1$) with the downstream systemic and vascular tier
($\mathcal{T}_5$). Homocysteine depends strongly on glomerular filtration, which finally aligns with
\citep{wollesen1999plasma}. Yet, the two markers remain conditionally dependent given the four
renal markers (partial $r=0.26$), so the link is not only a renal effect.

\smallskip
\noindent\textbf{Overall Interpretation.}
The twelve relationships retained as fully directed after transitive reduction
by both PC and FCI represent the strongest algorithmic agreement in this
experiment under the imposed biological ordering. As an additional stability
check, ten of them are adjacent under each algorithm in more than half of 200
bootstrap resamples (nine in at least 88\%). Agreement does not,
however, constitute independent biological validation because both algorithms
use the same participants, biomarker measurements, Fisher's \(Z\) tests, and
background-knowledge tiers.
The reduction in the number of fully directed relationships under
FCI is also informative. PC assumes causal sufficiency, whereas FCI permits
latent common causes. The smaller FCI directed representation therefore
identifies which orientations become less certain once this stronger PC
assumption is relaxed.

These results also clarify the consequences of domain aggregation. At the
nine-domain level, all 18 measurements contribute to the single Biomarkers node,
which allows the broader cardiovascular structure to remain tractable and
interpretable. At individual-variable resolution, additional inflammatory,
lipid-related, and renal relationships become visible.
The two analyses are therefore complementary rather than competing causal
models. The domain-level representation is appropriate for investigating
system-level relationships among major cardiovascular constructs, whereas the
individual-biomarker experiment demonstrates that finer internal structure is
necessarily hidden by aggregation.

Finally, the individual biomarker directions should not be interpreted as
confirmed biological mechanisms. All variables were measured observationally
at baseline, their directions depend partly on the predefined biological tiers,
and unmeasured physiological processes may influence several measurements
simultaneously. The experiment is therefore best interpreted as a
resolution-sensitivity analysis of the main domain-level framework.

\subsection{Summary of Empirical Findings}
\label{sec:discussion_main_findings}

Our most reproducible structural result was a central pathway connecting
modifiable exposures with adiposity, physiological burden, clinical
conditions, and mortality. Seven reduced relationships were shared by the
balanced reference graph and both full-cohort reductions:
\begin{equation}
\begin{aligned}
\text{Behavioral}&\rightarrow\text{Obesity},\\
\text{Diet}&\rightarrow\text{Obesity},\\
\text{Obesity}&\rightarrow\text{Metabolic},\\
\text{Obesity}&\rightarrow\text{Biomarkers},\\
\text{Metabolic}&\rightarrow\text{Conditions},\\
\text{Biomarkers}&\rightarrow\text{Conditions},\\
\text{Conditions}&\rightarrow\text{Outcome}.
\end{aligned}
\label{eq:discussion_stable_pathway}
\end{equation}

Expert-derived cardiovascular background knowledge had a stronger
practical influence on orientation than the Graphical Lasso candidate
restriction. The unconstrained PC and FCI outputs contained directions that
were difficult to reconcile with the adopted baseline-to-outcome causal model.
Introducing expert restrictions eliminated such inadmissible directions and
produced structures that could be interpreted within the intended
cardiovascular ordering. This does not mean that the constrained graphs are
necessarily the true graphs; it means that their interpretation is explicitly
conditional on the adopted cardiovascular assumptions.

\subsection{Biomedical Interpretation of the Stable Domain-Level Pathway}
\label{sec:discussion_domain_structure}

The recurring structure in
Equation~\ref{eq:discussion_stable_pathway} is broadly compatible with the
systems view of cardiovascular risk that motivated the domain representation.
The ATTICA literature describes cardiovascular risk as developing through
interacting lifestyle, dietary, anthropometric, metabolic, inflammatory, and
clinical factors rather than through isolated predictors
\cite{damigou2023lifestyle,damigou2024sleep,georgoulis2024meddiet}.
The learned graph captures a similar high-level organisation, although it
should not be interpreted as reproducing the biological mechanisms reported in
those studies.

\subsubsection{Behavioral and Dietary Pathways Through Obesity}

The stable reduced graph places both Behavioral and Diet upstream of
Obesity:
\begin{equation}
\text{Behavioral}
\rightarrow
\text{Obesity}
\leftarrow
\text{Diet}.
\end{equation}
The Behavioral domain represents physical inactivity and smoking burden,
whereas Diet represents stronger baseline adherence to the Mediterranean
diet. Their connection with the Obesity domain is compatible with the broader
ATTICA literature showing that long-term cardiovascular health is related to
patterns of lifestyle and dietary behaviour rather than to a single isolated
risk factor \cite{damigou2023lifestyle,damigou2024sleep}.

The interpretation should nevertheless remain at the domain level. The result
does not imply that every Behavioral component causes every anthropometric
measurement, nor does it establish that Mediterranean-diet adherence affects
mortality exclusively through obesity. In the unreduced reference graph,
Diet also had directed relationships with Biomarkers and Outcome.
Their removal during transitive reduction indicates redundant reachability in
the graph, not complete biological mediation.

The role of Diet also requires a precise interpretation. Within the scope of this study, Diet is not a pharmacological therapy but a representation of baseline
Mediterranean-diet adherence derived from the MedDietScore
\cite{panagiotakos2006meddietscore}. Consequently, an arrow originating from
Diet describes a causal hypothesis associated with variation in dietary
adherence under the adopted model. It should not be interpreted as the effect
of a uniquely defined clinical dietary intervention.

\subsubsection{Obesity as an Intermediate Cardiometabolic Domain}

From Obesity, the recurrent graph separates into two downstream bran\-ches:
\begin{equation}
\text{Obesity}
\rightarrow
\text{Metabolic}
\rightarrow
\text{Conditions},
\end{equation}
and
\begin{equation}
\text{Obesity}
\rightarrow
\text{Biomarkers}
\rightarrow
\text{Conditions}.
\end{equation}
This organisation supports the decision to keep Obesity, Metabolic,
Biomarkers, and Conditions as separate analytical constructs. Had these
variables been collapsed into a single cardiometabolic score, the distinction
between anthropometric burden, metabolic dysregulation, circulating laboratory
measurements, and diagnosed clinical conditions would have been lost.

The distinction is also meaningful relative to the ATTICA data structure.
Obesity is represented through anthropometric measurements, Metabolic through
continuous indices of glucose and metabolic regulation, Biomarkers through
inflammatory, lipid, oxidative, and renal measurements, and Conditions through
diagnosed diabetes, hypertension, and hypercholesterolaemia
\cite{atticaCodebook}. The learned convergence of Metabolic and Biomarkers on
Conditions is therefore clinically interpretable.

At the same time, part of this coherence may reflect the construction of the
domains themselves. For example, continuous lipid or glycaemic measurements
and their corresponding clinical diagnoses are medically related by
definition. A learned connection between these domains should therefore not be
presented as a novel biological discovery. Rather, it provides evidence that
the domain engineering preserved meaningful cardiovascular organisation while
reducing the original high-dimensional variable space.

\subsubsection{Clinical Conditions and Mortality}

The relationship
\begin{equation}
\text{Conditions}\rightarrow\text{Outcome}
\end{equation}
was one of the most stable relationships in the analysis. This places
established cardiometabolic disease downstream of metabolic and biomarker
burden and upstream of ten-year mortality, which is compatible with the
clinical interpretation adopted when constructing the expert cardiovascular
DAG.

An important distinction is that our Outcome domain represents
\emph{ten-year all-cause mortality}, not cardiovascular-specific mortality.
Consequently, this edge should not be interpreted as describing a purely
cardiovascular death mechanism. Cardiometabolic conditions may contribute to
mortality risk, but other causes of death and unmeasured health processes are
also represented implicitly in the outcome.
This distinction makes the result less directly comparable with ATTICA studies
whose principal outcome was cardiovascular-disease incidence over approximately
twenty years \cite{georgoulis2024meddiet,damigou2023lifestyle}. The agreement
is therefore at the level of cardiovascular risk organisation rather than an
attempt to reproduce the same endpoint.

\subsection{Mediterranean-Diet Findings in Relation to ATTICA Research}
\label{sec:discussion_meddiet_effect}

The Mediterranean-diet analysis provides the most direct connection between
the learned causal structure and an intervention-oriented question. Across all
four domain-level cohorts, higher baseline adherence was associated with lower
model-predicted ten-year mortality. This direction is consistent with previous
ATTICA research, in which healthier Mediterranean-diet patterns were associated
with more favourable long-term cardiovascular outcome
\cite{georgoulis2024meddiet,damigou2024sleep}.

This consistency should not be interpreted as a numerical replication.
Georgoulis et al.\ studied Mediterranean-diet trajectories and twenty-year
cardiovascular-disease incidence, whereas our present study uses baseline
adherence and ten-year all-cause mortality
\cite{georgoulis2024meddiet}. The exposure definition, follow-up period,
outcome, sampling strategy and statistical estimand are therefore different.
The contribution of the comparison is that the estimated direction does not
contradict the established ATTICA evidence, rather than that the effect sizes
should agree. In the contrastive cohort, the graph-adjusted risk difference
between $Q_3$ and $Q_1$ of the Diet score was $\widehat{\mathrm{RD}}_{\mathrm{contr.}}=-0.0107$
(Table~\ref{tab:full_effect_estimates}), i.e., about a $1.07$-percentage-point lower
marginal ten-year mortality risk at higher adherence. As noted above, this
quantity applies to the outcome-selected contrastive cohort and should not be
reported as a population-wide ATTICA intervention effect.

More generally, the Mediterranean-diet estimates remain dependent on the causal
graph. The contrastive-cohort graph identifies Demographics as a parent of Diet
and therefore includes it in the adjustment set. The three outcome-selected
graphs do not recover an observed parent of Diet and produce an empty
graph-implied adjustment set. The latter result should not be read as evidence
that Mediterranean-diet adherence is truly unconfounded. Unmeasured health
awareness, healthcare access, social circumstances, environmental exposures, or
other common causes may still affect both dietary adherence and mortality.

\section{Conclusions}
\label{chap:conclusion}

This study investigated how causal theory, biomedical domain knowledge, and
data-driven structure learning can be integrated into a practical and
interpretable workflow for observational cardiovascular research. The
theoretical foundation follows the Structural Causal Model perspective,
particularly the causal language and intervention-oriented reasoning described
by Bareinboim \cite{bareinboim2025causalai}.

Our empirical study operationalised these principles using the ATTICA cohort.
Heterogeneous baseline measurements were clinically reviewed, semantically
engineered, and organised into nine analytical domains.
The resulting representation reduced the dimensionality of the original
cardiovascular measurements while preserving interpretable distinctions
between background susceptibility, socioeconomic context, modifiable
exposures, physiological burden, established clinical conditions, and
ten-year all-cause mortality.
Our proposed Hybrid Causal AI workflow combined three complementary sources
of structural information. Cross-validated Graphical Lasso supplied an
undirected conditional-dependency support layer; PC and FCI used
conditional-inde\-pen\-dence evidence for structural discovery; and an expert
cardiovascular DAG supplied prior directional restrictions based on biomedical
plausibility and causal ordering. The selected causal structures were
subsequently used for graphical identification and estimation of the
Mediterranean-diet--mortality contrast.
The empirical results lead to the following main conclusions.

First, unconstrained causal discovery was insufficient to produce a
consistently interpretable cardiovascular structure. Both PC and FCI generated
orientations that conflicted with the adopted baseline-to-outcome causal
model. Introducing expert-derived directional background knowledge produced
acyclic and clinically interpretable structures. In the balanced reference
analysis, expert-constrained and hybrid PC and the fully directed FCI
representation converged on the same 13-edge directed structure, with the seven central relationships of Equation~\ref{eq:discussion_stable_pathway} remaining dominant.
Second, the experiments clarified the role of the sparse component of the
hybrid framework. Graphical Lasso initially retained 34 of the 36
possible domain pairs in the contrastive
cohort. After union with the expert-DAG skeleton, the hybrid
candidate spaces contained again 36 possible pairs. Graphical
Lasso therefore provided useful conditional-dependency information but only
limited adjacency pruning in the final implementation. The principal
orientation information came from the expert causal model together with the
PC and FCI orientation procedures.
Finally, the individual-biomarker experiment showed that
domain aggregation improves system-level tractability but conceals finer
relationships among inflammatory, lipid, systemic, and renal measurements.
The domain-level and biomarker-level analyses should therefore be interpreted
as complementary resolutions of the same observational system.

\smallskip
\noindent\textbf{Contributions.}
The principal contribution of this study is the methodological integration of the afore described compoments rather
than the development of a new causal-discovery algorithm. The work provides four main contributions:

\squishlist
    \item an operationalisation of SCM and Causal AI
    principles for an observational cardiovascular cohort analysis;

    \item an auditable semantic-engineering procedure that transforms
    heterogeneous ATTICA measurements into nine clinically interpretable domain for causal analysis;

    \item a comparative evaluation of unconstrained, expert-constrained, and
    hybrid PC and FCI discovery under explicitly separated statistical and
    biomedical sources of structural information;

    \item a graph-informed estimation and sensitivity analysis of the relationship between baseline Mediterranean-diet adherence and ten-year
    all-cause mortality.
\squishend

The main value of the framework is therefore transparency. The roles of
domain construction, sparse statistical evidence, expert knowledge,
conditional-independence testing, causal discovery, graphical identification,
and effect estimation remain distinguishable rather than being combined into
an opaque modelling procedure.

\smallskip
\noindent\textbf{Limitations.}
The conclusions remain subject to several limitations. The analysis is based
on observational data, and the learned structures depend on the domain
representation, Fisher's \(Z\) conditional-independence test, finite sample
size, the expert DAG, Graphical Lasso regularisation, and the assumptions of
PC and FCI. In particular, the expert DAG has a substantial influence on
orientation and should be regarded as an explicit prior causal model rather
than independently validated ground truth.

Domain aggregation also introduces abstraction. Although it improves
tractability and clinical interpretability, it may merge distinct mechanisms
and conceal measurement-level dependencies, as demonstrated by the
within-biomarker analysis.
Causal interpretation of the Mediterranean-diet results also remains
graph-dependent. An empty adjustment set in the sampling-ratio analyses does
not establish the absence of confounding, and adjustment for Demographics in
the full cohort does not exclude unmeasured socioeconomic, behavioural,
genetic, environmental, healthcare-related, or other common causes.

Finally, the bootstrap procedure quantifies sampling uncertainty conditional
on the selected graph and outcome model. It does not propagate uncertainty
from Graphical Lasso, causal discovery, expert-DAG specification, or
graphical identification. The effect estimates should therefore be understood
as graph-informed estimates under explicit causal assumptions rather than as
assumption-free evidence of the consequences of changing
Mediterranean-diet adherence.

\smallskip
\noindent\textbf{Future Work}
Several extensions could strengthen the proposed framework. External
validation in independent cardiovascular cohorts would provide the clearest
test of whether the learned system-level structure generalises beyond ATTICA.
Repeating causal discovery across resampled datasets and alternative expert
DAG specifications could quantify edge-level structural stability more
systematically.

Future work could also incorporate repeated longitudinal measurements.
Modelling changes in Mediterranean-diet adherence, obesity, metabolic status,
biomarkers, and clinical conditions over time would provide a more appropriate
basis for distinguishing temporal processes that are represented only through
causal assumptions in the current baseline analysis.

From a methodological perspective, alternative conditional-inde\-pen\-dence tests could be
evaluated for mixed and non-Gaussian biomedical variables. Structural
uncertainty could also be propagated into effect estimation by repeating
discovery and identification across bootstrap samples or across plausible
causal structures rather than conditioning on one selected directed
projection.

Sensitivity analysis for unmeasured confounding remains particularly
important for the Diet $-$ Outcome relationship. Formal mediation
analysis could additionally investigate the roles of Obesity, Metabolic
status, Biomarkers, and Conditions, provided that the required mediation
assumptions are made explicit. Such analyses would be preferable to
interpreting transitive reduction itself as evidence of biological mediation.

\bibliographystyle{ACM-Reference-Format}
\bibliography{references}

\appendix
\section{Semantic Biomedical Variable Engineering}
\label{sec:semantic_engineering}

The balanced-reference participant-level dataset contains 124 retained predictors with
heterogeneous names, formats, scales, coding systems, and biomedical meanings.
Before domain-score construction, these variables undergo a structured
semantic-engineering procedure consisting of three stages:
\squishlist
    \item systematic identification of candidate variable families;
    \item clinical and codebook-guided review of the candidate assignments;
    \item deterministic transformation of the retained variables into
    interpretable domain components.
\squishend

This separation prevents the final causal representation from being determined
only by variable names. Pattern-based identification provides reproducible
coverage of the available measurements, while final domain membership is based
on clinical meaning, measurement timing, completeness, and relevance to the
ten-year mortality question.

\subsection{Pattern- and Prefix-Based Variable Inventory}
\label{subsec:pattern_prefix_inventory}

The first stage constructs a broad inventory of the available ATTICA
measurements. Variable names are converted to a common letter case and compared
with predefined patterns associated with major cardiovascular concepts. Regular expressions are used to identify names that
contain common words, abbreviations, or character sequences. Prefix rules
similarly identify variables whose names begin with a predefined sequence.
The patterns cover broad variable families, including:
\squishlist
    \item demographics and family history;
    \item education and socioeconomic position;
    \item physical activity, smoking, and alcohol consumption;
    \item dietary intake and Mediterranean-diet adherence;
    \item body composition and anthropometry;
    \item glucose regulation and metabolic syndrome;
    \item lipid, inflammatory, oxidative, and renal biomarkers;
    \item diagnosed clinical conditions;
    \item psychological measurements; and
    \item follow-up and mortality outcome.
\squishend
For source variable \(X_j\), with name \(n_j\), the initial grouping rule is
\begin{equation}
B_j =
\begin{cases}
b, &
\text{if } n_j \text{ matches the pattern of group } b,\\
p, &
\text{if } n_j \text{ begins with a recognised prefix } p,\\
\text{manual review}, &
\text{if no predefined rule is satisfied}.
\end{cases}
\label{eq:initial_variable_grouping}
\end{equation}
The manual-review category ensures that unrecognised measurements are not
silently discarded. The resulting inventory records each source measurement,
its preliminary group, its completeness, and whether it remains eligible for
clinical review. This inventory should be seen as an organisational device and does not
constitute the final domain representation.

\subsection{Codebook-Guided Clinical Mapping of ATTICA Variables}
\label{subsec:audited_domain_mapping}

The preliminary assignments are subsequently reviewed using the ATTICA
codebook and the clinical interpretation of each measurement \cite{atticaCodebook}. Final matching
follows an auditable priority order:
\squishlist
    \item exact correspondence with the requested source measurement;
    \item correspondence after removing case and spacing differences;
    \item correspondence with a predefined name pattern;
    \item correspondence with an explicitly declared alternative name;
    \item approximate name similarity as a manual-review aid only.
\squishend

Approximate matching is not accepted automatically. Any such suggestion is
reviewed before the variable can enter the analytical pipeline. The audit
records the requested measurement, the identified source attribute, its
proposed clinical group, and the type of match used. In the balanced reference analysis,
all required measurements were identified without relying on approximate
matching.
The clinical groups used during review are intentionally more detailed than
the final causal domains. For example:
\squishlist
    \item physical activity and smoking are reviewed separately before being
    combined into the Behavioral domain;

    \item general obesity and abdominal obesity are reviewed separately before
    being combined into the Obesity domain;

    \item inflammatory, lipid, oxidative, and renal measurements are reviewed
    separately before being combined into the Biomarkers domain.
\squishend
This intermediate organisation supports clinical inspection while preserving
a concise nine-domain representation for causal discovery.

\subsection{Deterministic Recoding and Construction of Domain Components}
\label{subsec:deterministic_semantic_engineering}

After clinical review, the retained source measurements are transformed using
predefined semantic rules. These transformations are deterministic: the same
input values and rules produce the same engineered variables in every
execution.
The engineering procedure specifies, for each domain:
\squishlist
    \item the accepted source measurements;
    \item numerical and categorical conversion rules;
    \item handling of documented missing-value codes;
    \item construction of clinically meaningful indicators and indices;
    \item direction alignment of protective and adverse measurements;
    \item variables retained only for traceability;
    \item variables used directly in the final domain score.
\squishend

A \emph{trace variable} is retained to document or validate an engineering
decision but does not contribute directly to the final aggregated score.
Keeping trace variables separate from aggregation inputs makes it possible to
inspect how each domain was constructed without unnecessarily increasing the
number of causal-discovery nodes.
The engineering stage produces 104 engineered and trace variables. Of these,
42 are selected and once more manually inspected, before they are included into our final nine-domain representation.
\begin{table}[htb]
\centering
\caption{Outputs of the semantic biomedical engineering stage.}
\label{tab:semantic_engineering_outputs}
\begin{tabular}{lrr}
\toprule
\textbf{Domain} &
\textbf{Engineered \&} &
\textbf{Aggregation inputs} \\
& \textbf{trace variables} & \\
\midrule
Demographics            & 11  & 2  \\
Socioeconomic Status    & 9   & 3  \\
Behavioral              & 12  & 2  \\
Diet             & 5   & 1  \\
Obesity                 & 22  & 5  \\
Metabolic               & 10  & 7  \\
Biomarkers              & 24  & 18 \\
Conditions              & 10  & 3  \\
Outcome                & 1   & 1  \\
\midrule
\textbf{Total}          & \textbf{104} & \textbf{42} \\
\bottomrule
\end{tabular}
\end{table}











    

\listoffixmes
\end{document}